\documentclass[a4paper,fleqn]{cas-sc}

\usepackage[authoryear,longnamesfirst]{natbib}
\usepackage{amsmath}
\usepackage{amsfonts}
\usepackage{amssymb}
\usepackage{amsthm}
\usepackage{booktabs}
\usepackage{tikz}
\usetikzlibrary{positioning,calc,arrows.meta,fit}
\usepackage[utf8]{inputenc}
\usepackage[nolist]{acronym}
\usepackage{bm}
\usepackage{subcaption}
\usepackage{algorithmicx}
\usepackage{algpseudocode}
\usepackage{algorithm}
\usepackage{arydshln}

\newdefinition{definition}{Definition}

\newtheorem{proposition}{Proposition}

\begin{document}

\begin{acronym}
\acro{cka}[CKA]{Centered Kernel Alignment}
\acro{ffnn}[FFNN]{Feedforward Neural Network}
\acro{fl}[FL]{Federated Learning}
\acro{lwpfl}[LWPFL]{Layer-wise Personalized Federated Learning}
\acro{pfl}[pFL]{Personalized Federated Learning}
\acro{sota}[SOTA]{state-of-the-art}
\acro{relu}[ReLU]{Rectified Linear Unit}
\acro{gelu}[GELU]{Gaussian Error Linear Unit}
\acro{silu}[SILU]{Sigmoid Linear Unit}
\end{acronym}

\let\WriteBookmarks\relax
\def\floatpagepagefraction{1}
\def\textpagefraction{.001}

\shorttitle{Layer-wise Client Geometry for Personalized Federated Learning}
\shortauthors{C. Pérez-Corral}

\title[mode=title]{
Layer-wise Client Geometry for Personalized Federated Learning
}

\author[1]{Cristian Pérez-Corral}
\cormark[1]
\author[1]{José I. Mestre}
\author[1]{Alberto Fernández-Hernández}
\author[1]{Vicent Navarro Arroyo}
\author[2]{Manuel F. Dolz}
\author[1]{Enrique S. Quintana-Ortí}

\affiliation[1]{
    organization={Department of Computer Engineering, Universitat Politècnica de València},
    address={Camí de Vera s/n, 46022},
    city={Valencia},
    country={Spain}
}
\affiliation[2]{
    organization={Department of Computer Science and Engineering, Universitat Jaume I},
    address={Avinguda de Vicent Sos Baynat, s/n, 12071},
    city={Castellón},
    country={Spain}
}

\cortext[cor1]{Corresponding author (cpercor@upv.es)}

\begin{abstract}
Personalized federated learning must decide how much each client should draw on its peers. Because the layers of a neural network capture features at different levels of abstraction, the answer may vary across layers. We ask whether the way locally trained models organize a common set of inputs can guide this choice at each layer. To do that, we propose Layer-wise Activation Geometry Aggregation (LAGA), which describes each layer of a client model by the pairwise disparities between the binary activation patterns it assigns to a shared probe set. Distances between these descriptions define a collaboration graph for each layer and round, and each client averages every shared parameter block with weights that combine its peers' sample counts with their layer-wise affinity, which amounts to one smoothing step on that layer's graph. In a controlled study on Digits, the distances recovered client groups defined by their label distributions, with clearer separation in the deeper layer. Across 72 image classification scenarios with Dirichlet label skew, compared with FedAvg and seven personalized federated learning baselines, LAGA obtained the best mean rank, ranked first in 34 scenarios and exceeded FedALA, the strongest baseline by mean rank, by 1.44 percentage points on average. These results suggest that layer-wise representation geometry is a useful signal for deciding which clients should contribute to each layer.
\end{abstract}

\begin{highlights}
\item Activation-pattern distances distinguish client groups by label distribution.
\item LAGA uses activation geometry to weight client contributions at each layer.
\item Collaboration weights are computed in closed form, with no trainable components.
\item LAGA achieves the best mean rank and wins 34 of 72 image classification scenarios.
\end{highlights}


\maketitle

\section{Introduction}
\label{sec:intro}
The rapid growth of mobile, edge, and distributed systems over the last decade has substantially increased the computational demands associated with processing and storing the data they generate~\citep{chen2014bigdata}. However, centralizing all this information is often impractical: large volumes of data may be generated continuously, while privacy, communication, and resource constraints can limit its transfer to remote infrastructures. This has motivated the development of collaborative on-device learning paradigms, in which multiple clients jointly train machine learning models without requiring all data to be collected in a single location. Among these approaches, \ac{fl} has attracted particular attention by coordinating the learning process through a central server, typically with greater computational resources, while keeping the clients' local data within their own environments.

While traditional \ac{fl} aims to learn a single global model that performs well across all participating clients, this objective may be inadequate when client data distributions differ substantially. Statistical heterogeneity can cause local updates to drift in different directions and ultimately degrade the performance of the global model on individual clients~\citep{karimireddy2020scaffold}. \ac{pfl} addresses this limitation by learning client-specific models that retain the benefits of collaboration while adapting to each client's local data. Existing approaches achieve this personalization in different ways, including separating shared and client-specific model components~\citep{collins2021fedrep}, adapting a common model to each client through local or meta-learning procedures~\citep{fallah2020personalized}, and coupling global and personalized models through regularized or bi-level optimization objectives~\citep{dinh2020pfedme,li2021ditto}.

A remaining challenge is to determine not only how much clients should collaborate, but also which clients should exchange information at each part of the model. Several methods fix this split in advance, sharing a common feature extractor while personalizing the classifier, as in FedBABU~\citep{oh2022fedbabu} and FedRoD~\citep{chen2022fedrod}. Others learn layer-wise collaboration from training signals, for example through hypernetworks that output client- and layer-specific aggregation weights~\citep{ma2022pfedla} or through gradient and parameter correlations computed at each layer~\citep{nguyen2026fedlag,du2026fedhypergraph}. 

We ask a complementary question: does the way a layer organizes a common set of inputs indicate which peers can usefully contribute to the corresponding block of a client's model? A signal of this kind is computed from the behavior of the models on a shared probe and requires no additional trainable components. To address this question, we characterize each locally trained model by how its binary activation patterns organize such probe. At each layer, we measure how differently pairs of probe inputs are positioned with respect to the partition induced by that layer and we compare two clients by how much these pairwise disparities differ. Building on this description, we propose Layer-wise Activation Geometry Aggregation (LAGA). In every communication round, LAGA turns the distances at each shared layer into a collaboration graph and uses it to compute client-specific aggregation weights, so that different layers of the same model may draw on different peers and with different strengths. Each aggregation step can be read as a smoothing step on such collaboration graph. We then evaluate whether these distances reflect client heterogeneity and whether the resulting aggregation improves personalized accuracy.

The main contributions of this work are as follows:
\begin{itemize}
    \item We define a layer-wise divergence between models as the distance between the pairwise activation-pattern disparities they induce on a shared probe.
    \item We propose LAGA, a \ac{pfl} aggregation rule that turns these distances into a collaboration graph for each layer and round without additional trainable components, and we interpret each aggregation step as smoothing over that graph.
    \item We provide evidence at two levels: a controlled study showing that the distances detect groups of clients with different label distributions, and a benchmark over 72 image classification scenarios against FedAvg and seven \ac{pfl} methods.
\end{itemize}

The remainder of this work is organized as follows. Section~\ref{sec:related_work} reviews related work on \ac{pfl}, including similarity-aware, layer-wise, and representation-guided approaches. Section~\ref{sec:methodology} introduces the layer-wise divergence, the LAGA aggregation rule, and an interpretation of the aggregation step. Section~\ref{sec:experiments} first examines, in a controlled study on Digits, whether activation-pattern distances reflect differences in client label distributions, and then compares LAGA with \ac{sota} baselines on image classification benchmarks under different degrees of label skew, federation sizes, and aggregation schedules. Finally, Section~\ref{sec:conclusion} summarizes the main findings and concludes the work.
\section{Related Work}
\label{sec:related_work}

\paragraph{Personalized Federated Learning.} Federated learning was originally formulated around the optimization of a
single shared model, with FedAvg aggregating locally trained client models
into a common global model~\citep{mcmahan2017fedavg}. FedProx adds a proximal penalty to the local objective to keep client updates close to the global model~\citep{li2020fedprox}.
Under statistical heterogeneity, however, a single model may not adequately
represent all participating clients, motivating \ac{pfl}, which aims to
learn client-specific models by leveraging shared knowledge while adapting
to the particular characteristics of each client. Several approaches introduce personalization through
client-specific objectives or model decompositions. pFedMe formulates personalization through Moreau envelopes of
client-specific objectives, yielding a bi-level optimization problem that couples
personalized and global models~\citep{dinh2020pfedme}, while Ditto instead decouples global and personalized
optimization, learning client-specific models through proximal regularization toward a separately optimized global model~\citep{li2021ditto}. FedRep learns a shared feature representation while maintaining client-specific prediction heads, exploiting the
assumption that part of the learned representation can be transferred
across clients~\citep{collins2021fedrep}. Per-FedAvg learns a shared initialization for rapid local adaptation~\citep{fallah2020personalized}. In FedALA, each client learns how to combine the broadcast global parameters with its previous local parameters before training~\citep{zhang2023fedala}. FedBABU trains the feature extractor during federation with a fixed classifier, then adapts the classifier locally at evaluation~\citep{oh2022fedbabu}. FedRoD pairs a shared generic predictor with a lightweight local predictor that adapts it to each client's data~\citep{chen2022fedrod}.

\paragraph{Similarity-aware Federated Learning.} A different family of approaches seeks to determine which clients
should collaborate based on their similarities or expected mutual benefits. Clustered federated learning methods, such as CFL and IFCA, partition clients into groups expected to share compatible learning objectives~\citep{sattler2021cfl,ghosh2020ifca}. Such hard partitions can be too restrictive when collaboration is better represented by continuous or overlapping relationships. FedAMP therefore uses attentive message passing to promote stronger collaboration between similar clients~\citep{huang2021fedamp}, whereas FedFomo estimates client-specific model combinations according to the observed benefit of models received from other participants~\citep{zhang2021fedfomo}. Graph-based formulations make these relationships explicit. Structured Federated Learning models client-wise relations through a graph that can either be given or learned~\citep{chen2022pflgraph}, while pFedGraph infers a collaboration graph from pairwise model similarities and client dataset sizes~\citep{ye2023pfedgraph}.  More recently, pFedCCG studied the geometry and dynamics of collaboration matrices, showing that uncontrolled collaboration may degenerate toward global consensus or spontaneous clustering and proposing a constrained Markovian collaboration geometry~\citep{yin2026pfedccg}.

\paragraph{Layer-wise Personalized Federated Learning.}
\ac{lwpfl} methods build on the observation that different layers of a neural network may benefit differently from collaboration, enabling finer-grained personalization than whole-model aggregation. pFedLA learns client- and layer-specific aggregation weights through dedicated hypernetworks, allowing each client to combine layers from different models with varying contributions~\citep{ma2022pfedla}. FedCKA employs \ac{cka}-based regularization to encourage representational alignment between local and global models at selected early layers~\citep{son2022fedcka}. FedLAG identifies conflicting layers through pairwise gradient comparisons and keeps them local rather than including them in global aggregation~\citep{nguyen2026fedlag}. FedHyperGraph learns layer-wise correlation graphs from client model parameters in hyperbolic space and uses them to guide personalized aggregation~\citep{du2026fedhypergraph}. 

\paragraph{Representation-guided Federated Learning.}
\begin{table*}[t]
\centering
\caption{Comparison of LAGA with the federated learning methods reviewed in Section~\ref{sec:related_work}, grouped as in that section. A check mark indicates the methods used as baselines in Section~\ref{sec:experiments}.}
\label{tab:related-comparison}
\resizebox{\textwidth}{!}{
\begin{tabular}{@{}llllll@{}}
\toprule
Method & Collaboration signal & Granularity & Extra information & Mixing weights & Baseline \\
\midrule
\multicolumn{6}{@{}l}{\textit{Global and personalized federated learning}} \\
FedAvg (2017) & None & Model & None & Sample size & \checkmark \\
FedProx (2020) & None & Model & None & Sample size & \\
pFedMe (2020) & None & Model & None & Sample size & \\
Per-FedAvg (2020) & None & Model & None & Sample size & \\
Ditto (2021) & None & Model & None & Sample size & \checkmark \\
FedRep (2021) & None & Model (local head) & None & Sample size & \\
FedBABU (2022) & None & Model (local head) & None & Sample size & \checkmark \\
FedRoD (2022) & None & Model (local head) & None & Sample size & \checkmark \\
FedALA (2023) & None & Element-wise (local) & None & Learned mixing & \checkmark \\
\midrule
\multicolumn{6}{@{}l}{\textit{Similarity-aware federated learning}} \\
IFCA (2020) & Loss of cluster models & Model (clusters) & None & Cluster average & \\
CFL (2021) & Update similarity & Model (clusters) & None & Cluster average & \\
FedAMP (2021) & Parameter distances & Model & None & Attention function & \checkmark \\
FedFomo (2021) & Validation benefit & Model & Local validation split & Estimated benefit & \\
SFL (2022) & Given or learned graph & Model & Optional client graph & Graph propagation & \\
pFedGraph (2023) & Parameter similarity & Model & None & Graph optimization & \checkmark \\
pFedCCG (2026) & Static data-distribution template & Model & Client label distributions & Kernel projection & \\
\midrule
\multicolumn{6}{@{}l}{\textit{Layer-wise personalized federated learning}} \\
pFedLA (2022) & Learned & Layer & None & Hypernetworks & \checkmark \\
FedCKA (2022) & Representation alignment & Early layers & None & Sample size & \\
FedLAG (2026) & Layer-wise update conflicts & Layer (shared/local) & None & Top-$k$ layer selection & \\
FedHyperGraph (2026) & Hyperbolic embeddings & Layer & None & Learned attention graph & \\
\midrule
\multicolumn{6}{@{}l}{\textit{Representation-guided federated learning}} \\
FED-PUB (2023) & Functional embeddings & Model & Random graphs & Similarity & \\
Equitable-FL (2024) & Activation vectors on local data & Model & None & Spectral clustering & \\
\midrule
LAGA (ours) & Activation-pattern geometry & Layer & Synthetic probe & Closed-form affinity & -- \\
\bottomrule
\end{tabular}
}
\end{table*}
Other approaches exploit learned representations or functional model responses to identify relationships between clients. FED-PUB constructs functional embeddings by evaluating local GNNs on common random graphs, using their similarities to guide personalized aggregation~\citep{baek2023fedpub}. Equitable-FL derives client similarities from activation vectors and applies spectral clustering to balance the contributions of different client groups during global aggregation~\citep{upadhyay2024equitable}.

Representational similarity analysis (RSA) characterizes a representation by the matrix of pairwise dissimilarities it induces among common inputs~\citep{kriegeskorte2008rsa}. \ac{cka} compares centered similarity matrices~\citep{kornblith2019cka}. SVCCA and PWCCA compare representations through canonical correlation~\citep{raghu2017svcca,morcos2018pwcca}. In ReLU networks, the activation signs used here encode the regions induced by the units' activation boundaries~\citep{montufar2014regions,hanin2019complexity}. LAGA follows the relational construction of RSA. It uses normalized Hamming dissimilarities between binary activation patterns to construct one dissimilarity matrix per client and layer on the shared probe. Distances between these matrices determine how much each peer contributes to a client's update at each shared layer and communication round.

Table~\ref{tab:related-comparison} summarizes how these methods decide which clients collaborate. Methods in the first group learn a single global model, possibly with personalized components, and do not decide which peers contribute to each client. Among those that do, most derive collaboration from model parameters, gradients, or updates, either for the whole model or layer by layer, and several learn the mixing weights through an auxiliary optimization. pFedCCG instead fixes a whole-model template from client data statistics, while FED-PUB and Equitable-FL compare functional responses or activations at the level of the whole model. LAGA combines a functional signal with layer-wise granularity: it compares how each layer organizes a shared probe and turns the resulting distances into aggregation weights in closed form, without additional trainable components.

Although many \ac{pfl} methods have been proposed, we compare LAGA with seven of them, chosen so that each represents one of the main mechanisms reviewed above: proximal coupling to a global model (Ditto), adaptive local aggregation (FedALA), a shared feature extractor with a personalized classifier (FedBABU and FedRoD), similarity-based collaboration at the model level (FedAMP and pFedGraph), and learned layer-wise aggregation (pFedLA). When several methods share a mechanism, we selected the more recent ones. All seven have public implementations, operate in the same setting as LAGA, in which a central server aggregates the clients' parameters without auxiliary data, and can be run under a common local-training protocol. Clustered methods such as CFL and IFCA were not included because they require the number of clusters or the splitting thresholds to be set for each scenario. Other methods target different settings: FED-PUB is designed for graph neural networks, SFL for clients connected by a known or learned relation graph, and Equitable-FL for balancing client contributions to a single global model. FedFomo requires each client to download and evaluate peer models on a local validation split, and FedCKA regularizes local training rather than deciding which clients collaborate. Together with FedAvg, the selected baselines already require 1,944 federated runs across the 72 scenarios and three seeds. The most recent methods, pFedCCG, FedLAG, and FedHyperGraph, were published in 2026, after our experimental protocol was fixed, and no public implementation of FedHyperGraph was available.

\section{Methodology}
\label{sec:methodology}
Consider an \ac{fl} system with a central server and a set of clients \(V=\{1,\ldots,N\}\). Each client \(i\in V\) holds a private training set \(\mathcal S_i=\{x_{i,1},\ldots,x_{i,n_i}\}\) drawn from an unknown distribution \(\mathcal D_i\), which may differ across clients. In the standard federated setting, the clients collaborate to train a common model with parameters \(\theta\) by minimizing
\[
    \min_{\theta}\;
    G\bigl(F_1(\theta),\ldots,F_N(\theta)\bigr),
    \qquad \text{where} \qquad
    F_i(\theta)
    =
    \mathbb{E}_{x\sim\mathcal{D}_i}
    \bigl[\ell_i(\theta;x)\bigr],
\]
where \(F_i\) denotes the population objective of client \(i\), and \(G(\cdot)\) combines the client-specific objectives into a common federated objective. A standard choice is the sample-size-weighted average~\citep{mcmahan2017fedavg},
\[
    G\bigl(F_1,\ldots,F_N\bigr)
    =
    \sum_{i=1}^{N} p_i F_i,
    \qquad
    p_i=\frac{n_i}{\sum_{j=1}^{N}n_j}.
\]
When client data distributions differ, a single model may be poorly suited to some clients. In \ac{pfl}, each client \(i\in V\) instead learns its own model with parameters \(\theta_i\). The corresponding objective can be written in the general form
\[
    \min_{\theta_1,\ldots,\theta_N}
    G\bigl(F_1(\theta_1),\ldots,F_N(\theta_N)\bigr),
\qquad \text{where} \qquad
    F_i(\theta_i)
    =
    \mathbb{E}_{x\sim\mathcal{D}_i}
    \bigl[\ell_i(\theta_i;x)\bigr].
\]
If \(G\) is the sample-size-weighted sum above and the client models are unconstrained, the personalized objective is separable, since each term depends only on its own \(\theta_i\). Each client can therefore minimize its loss independently. Existing \ac{pfl} methods introduce collaboration in different ways. Ditto and pFedMe tie personalized models to a common reference through proximal regularization~\citep{li2021ditto,dinh2020pfedme}, while clustered methods share a model within each group of clients~\citep{sattler2021cfl,ghosh2020ifca}.
FedRep shares a feature extractor across clients while keeping their prediction heads local~\citep{collins2021fedrep}.

Even among layers eligible for aggregation, the same pair of clients may organize a common set of inputs similarly at one layer and differently at another. This motivates allowing the contribution of a source client \(j\) to a receiving client \(i\) to vary across layers. We represent these relationships by a weighted collaboration graph \(\mathcal G_l^t\) on \(V\) for each layer \(l\) in the set \(\mathcal L_s\) of shared layers and each communication round \(t\), and use the graph to determine how much each client's locally trained parameters contribute to the update. Activation patterns describe how a neural network organizes its inputs at each layer~\citep{hartmann}, which can be used to compare client models and construct their collaboration graphs. The binary activation pattern indicates which units are active for a given input, so comparing two patterns within a model tells us to what extent the two inputs activate the same units. In previous work~\citep{percorflics}, we introduced a similar divergence to detect atypical clients in \ac{fl} by comparing their models with a reference. Here we use it for a different purpose: we compare every pair of clients layer by layer, build a collaboration graph for each layer in every round, and turn these graphs into personalized aggregation weights. We characterize each locally trained model on a common probe set \(\mathcal P=\{x_1,\ldots,x_m\}\)\footnote{Probe inputs can be drawn from a public dataset or generated synthetically. Section~\ref{sec:experiments} describes how we construct the probe sets used in our experiments}: two models are then considered similar at a layer if the same pairs of probe inputs tend to elicit similar or dissimilar patterns in both models. After local training in each round, the server uses the resulting distances to weight the edges of the collaboration graph for each shared layer. These weights determine how much each source client contributes to the receiving client's parameter update at that layer. We refer to this procedure as LAGA.

\subsection{Measuring client similarity through activation patterns}
\label{subsec:activation_geometry}
Let \(f_\theta\) be a \ac{ffnn} with $L$ layers, where \(\theta\)
denotes its collection of parameters. The network can be expressed as
a composition of layer transformations,
\(
f_\theta
=
f_\theta^L\circ\cdots\circ f_\theta^1,
\)
where each layer transformation \(f_\theta^l\) applies a coordinate-wise activation \(\sigma_l\) to an affine map,
\(
f_\theta^l
=
\bigl(h\mapsto\sigma_l(M_lh+b_l)\bigr).
\) 
Let
\(
z_l^\theta(x)
=
M_l h_{l-1}^\theta(x)+b_l
\)
denote the preactivation at layer \(l\) for input \(x\), where \(h_{l-1}^\theta(x)\) is the representation entering that layer. Each row \(m_{l,r}^{\top}\) of \(M_l\), together with its corresponding bias \(b_{l,r}\), defines a hyperplane \(
m_{l,r}^{\top}h+b_{l,r}=0
\)
in the representation space of that layer. Together, these hyperplanes partition such space into polyhedral regions. Any two representations in the interior of the same region have
the same pre-activation signs. This gives a binary description of the region containing \(h\), with one bit per unit, which we
formalize in the following definition.
\begin{definition}[Activation pattern]
For a layer \(l\), the activation pattern induced by an input \(x\) is defined as
\(
a_l^\theta(x)
=
\mathbb{1}\!\left\{z_l^\theta(x)>0\right\}
\in \{0,1\}^{q_l},
\)
where \(q_l\) is the length of the activation pattern and the inequality is applied component-wise.
\end{definition}

With \ac{relu} activations, \(a_l^\theta(x)\) identifies the region, among those defined above, on which the layer acts as a single affine map. For smooth activations such as \ac{gelu} and \ac{silu}, the pattern still identifies the region of the partition that contains the input, but the layer is no longer affine within each region. All architectures evaluated in Section~\ref{sec:experiments} use \ac{relu}.

For a fixed architecture, we use \(\theta\) to denote the model parameters and, by a slight abuse of notation, the  corresponding network \(f_\theta\). Given two inputs \(x\) and \(y\), we compare their activation patterns at layer \(l\) to determine how often their representations fall on different sides of the hyperplanes induced by that layer. We formalize this comparison through the following notion of activation-pattern disparity.

\begin{definition}[Activation-pattern disparity]
Given two samples \(x,y\in\mathcal X\), we define the activation-pattern disparity induced by model \(\theta\) at layer \(l\) as
\(
Q_l^\theta(x,y)
=
\frac{1}{q_l}
H\!\left(
a_l^\theta(x),
a_l^\theta(y)
\right),
\)
where \(H(\cdot,\cdot)\) denotes the Hamming distance and $q_l$ is the number of units of layer $l$.
\end{definition}

The quantity \(Q_l^\theta(x,y)\) measures the fraction of units at layer \(l\) whose activation states differ between \(x\) and \(y\). Geometrically, it quantifies how differently the two inputs are positioned relative to the hyperplanes that partition the layer's input space. Taken across pairs of inputs, these disparities describe how the model organizes its representations at that layer. The following definition compares two models by measuring how much their disparities differ on the same input pairs.

\begin{definition}[Layer-wise geometric divergence]
Let \(f_\theta\) and \(f_{\theta'}\) be two neural networks with the same monitored architecture, and let \(\mu\) denote a reference distribution over the input space \(\mathcal X\). Their geometric divergence at layer \(l\) is

\begin{equation}
d_l^\mu(\theta,\theta')
=
\left(
\int_{\mathcal X}
\int_{\mathcal X}
\left|
Q_l^\theta(x,y)
-
Q_l^{\theta'}(x,y)
\right|^2
\,d\mu(x)\,d\mu(y)
\right)^{1/2}.
\label{eq:population_divergence}
\end{equation}
\end{definition}

The quantity \(d_l^\mu\) is the \(L^2(\mu\otimes\mu)\) distance between the disparity functions induced by two models. It defines a pseudometric on the model space because distinct models can induce the same disparity function \(\mu\otimes\mu\)-almost everywhere, yielding zero distance. We collect these layer-wise distances in the vector
\(
    \mathbf d^\mu(\theta,\theta')
    =
    \bigl(d_1^\mu(\theta,\theta'),\ldots,d_L^\mu(\theta,\theta')\bigr)
    \in \mathbb R_{\geq 0}^L.
\)
In practice, we take \(\mu\) to be the empirical measure on the probe set \(\mathcal P=\{x_1,\ldots,x_m\}\), so that Eq.~\eqref{eq:population_divergence} becomes
\[
\widehat d_l(\theta,\theta')
=\frac{1}{m}\Bigl(\sum_{p,q=1}^{m}\bigl(Q_l^\theta(x_p,x_q)-Q_l^{\theta'}(x_p,x_q)\bigr)^2\Bigr)^{1/2},
\]
where the sum runs over all ordered pairs of probe inputs; the diagonal terms vanish because \(Q_l^\theta(x,x)=0\).
\subsection{Graph-based personalized aggregation}
\label{subsec:temporal_geometry}
\begin{algorithm}[tpb]
\caption{Layer-wise Activation Geometry Aggregation (LAGA)}
\label{alg:layerwise_aggregation}
\begin{algorithmic}[1]
\Require Common initialization \(\theta_i^0=\theta^0\) for all \(i\in V\); probe set \(\mathcal P=\{x_1,\ldots,x_m\}\); shared layers \(\mathcal L_s\); number of rounds \(R\)
\Ensure Personalized models \(\{\theta_i^R\}_{i\in V}\)
\For{\(t=0,\ldots,R-1\)} \label{alg:laga:round}
    \ForAll{\(i\in V\) in parallel} \Comment{Client side} \label{alg:laga:clients}
        \State \(\widetilde{\theta}_i^{\,t+1}\gets\textsc{LocalTrain}(\theta_i^t,\mathcal S_i)\) \label{alg:laga:local}
        \State Upload \(\widetilde{\theta}_i^{\,t+1}\) and \(n_i\) to the server \label{alg:laga:upload}
    \EndFor
    \ForAll{\(l\in\mathcal L_s\)} \Comment{Server side} \label{alg:laga:layers}
        \ForAll{\(i\in V\)} \label{alg:laga:clientsl}
            \State \(A_{i,l}\gets\bigl[a_l^{\widetilde{\theta}_i^{\,t+1}}(x_1),\ldots,a_l^{\widetilde{\theta}_i^{\,t+1}}(x_m)\bigr]^{\top}\in\{0,1\}^{m\times q_l}\) \label{alg:laga:patterns}
            \State \((Q_{i,l})_{pq}\gets\frac{1}{q_l}H\bigl((A_{i,l})_{p},(A_{i,l})_{q}\bigr)\) for \(p,q=1,\ldots,m\) \label{alg:laga:disparity}
        \EndFor
        \State \(\mathbf d^t(i,j)[l]\gets\frac{1}{m}\,\|Q_{i,l}-Q_{j,l}\|_F\) for all \(i,j\in V\) \label{alg:laga:distance}
        \State \(\rho_l^t\gets\max_{p,q\in V}\mathbf d^t(p,q)[l]\);\ \((D_l^t)_{ij}\gets\mathbf d^t(i,j)[l]/\rho_l^t\) if \(\rho_l^t>0\), and \(0\) otherwise \label{alg:laga:normalize}
        \State \(s_{ij,l}^t\gets 1-(D_l^t)_{ij}\) for all \(i,j\in V\) \label{alg:laga:affinity}
        \State \(w_l^t(i,j)\gets n_j s_{ij,l}^t\big/\sum_{k\in V}n_k s_{ik,l}^t\) for all \(i,j\in V\) \label{alg:laga:weights}
        \State \(\theta_{i,l}^{t+1}\gets\sum_{j\in V}w_l^t(i,j)\,\widetilde{\theta}_{j,l}^{\,t+1}\) for all \(i\in V\) \Comment{Eq.~\eqref{eq:layerwise_aggregation}} \label{alg:laga:aggregate}
    \EndFor
    \ForAll{\(i\in V\)} \label{alg:laga:clientsd}
        \State Form \(\theta_i^{t+1}\) from \(\{\theta_{i,l}^{t+1}\}_{l\in\mathcal L_s}\) and the classifier and batch-normalization statistics of \(\widetilde{\theta}_i^{\,t+1}\) \label{alg:laga:assemble}
        \State Send \(\theta_i^{t+1}\) to client \(i\) \label{alg:laga:download}
    \EndFor
\EndFor
\State \Return \(\{\theta_i^R\}_{i\in V}\) \label{alg:laga:return}
\end{algorithmic}
\end{algorithm}
In round \(t\), each client \(i\in V\) trains its current model
\(\theta_i^t\) on its local data, obtaining \(\widetilde{\theta}_i^{\,t+1}\). The server then evaluates the locally trained models on the common probe set \(\mathcal P\) and uses the distances defined in the previous subsection to compare them. Applying \(\mathbf d^\mu\) with \(\mu\) the empirical measure on \(\mathcal P\), we obtain the layer-wise distances between clients \(i\) and \(j\) in round \(t\)
\(
\mathbf d^t(i,j)
=
\bigl(
d_l^\mu(
\widetilde{\theta}_i^{\,t+1},
\widetilde{\theta}_j^{\,t+1}
)
\bigr)_{l\in\mathcal L_s}.
\)
The sequence \(\{\mathbf d^t(i,j)\}_{t=0}^{R-1}\) therefore shows how the distances between clients \(i\) and \(j\) vary across layers and how they change over successive communication rounds. 

Even when clients train for the same task, differences in their local data can lead their models to rely on different features. For example, two image classifiers may respond similarly to edges and textures in early layers but rely on different cues to distinguish the classes most common in their respective training sets. Since client similarity can vary across layers, we use the distances at each monitored layer to determine how much each client contributes to the corresponding parameter block. Note that, while the distances do not depend on the ordering of hidden units, coordinate-wise averaging does. As in FedAvg and other parameter-averaging methods~\citep{mcmahan2017fedavg}, LAGA relies on a common initialization and on synchronization at every round to keep the units of different clients aligned.

We start from the sample-size weighting used in FedAvg and modulate each source client's contribution by its affinity to the receiving client. To define this affinity on a common scale within layer \(l\) and round \(t\), we let
\(\rho_l^t=\max_{p,q\in V}\mathbf d^t(p,q)[l]\) and set
\((D_l^t)_{ij}=\mathbf d^t(i,j)[l]/\rho_l^t\) when \(\rho_l^t>0\), with \(D_l^t=0\) otherwise. We turn this normalized distance into an affinity that scales the sample-size weight of the source client. The affinity decreases linearly from one, when the two clients are at zero distance, to zero, at the largest distance observed at that layer and round, so that \(s_{ij,l}^t=1-(D_l^t)_{ij}\). Normalizing by the largest distance places all layers and rounds on a common scale without introducing a bandwidth hyperparameter; as a consequence, the most distant pair at each layer and round always receives zero affinity, so LAGA is intended for federations with more than two clients.

For each receiving client \(i\), the server scales the sample count
of each source client \(j\) by its affinity to \(i\), normalizes the resulting weights, and uses them to average the locally trained parameters of the corresponding block:
\begin{equation}
    w_l^t(i,j)
    = \frac{n_j s_{ij,l}^t}{\sum_{k\in V} n_k s_{ik,l}^t}, \qquad
    \theta_{i,l}^{t+1}
    = \sum_{j\in V} w_l^t(i,j)\,\widetilde{\theta}_{j,l}^{\,t+1}.
\label{eq:layerwise_aggregation}
\end{equation}
The self-affinity \(s_{ii,l}^t=1\) ensures that the denominator includes the positive term \(n_i\). Each row of \(W_l^t=[w_l^t(i,j)]_{i,j\in V}\) therefore sums to one. Although the affinities are symmetric, the aggregation weights can differ in the two directions because each receiving client normalizes its own set of affinity-weighted sample counts. If all distances vanish, every row of \(W_l^t\) reduces to the sample-size proportions \(p_j\). The matrix \(W_l^t\) thus specifies who contributes to whom and by how much in the collaboration graph for layer \(l\) and round \(t\). Stacking the clients' parameter blocks as rows gives \(\Theta_l^{t+1}=W_l^t\widetilde{\Theta}_l^{\,t+1}\). 

\begin{figure}
    \centering
    \includegraphics[width=1\linewidth]{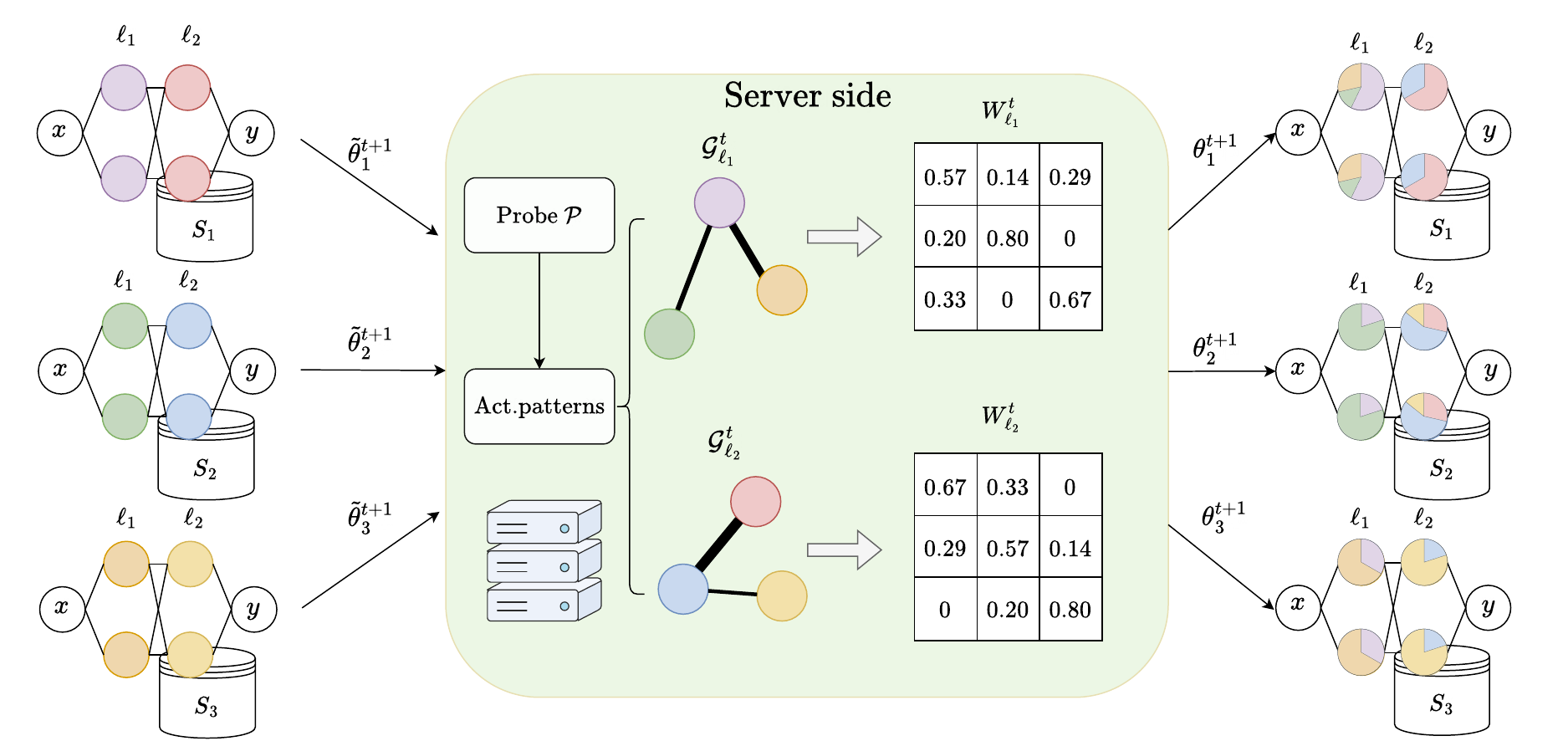}
    \caption{One round \(t\) of LAGA with three clients and two shared layers. Each client \(i\) trains its model on its local data \(\mathcal S_i\) and uploads the locally trained model \(\tilde\theta_i^{t+1}\) to the server. The server evaluates the uploaded models on the probe set \(\mathcal P\), extracts their activation patterns at each shared layer, and compares the resulting disparities to obtain the layer-wise distances between clients. These distances define one collaboration graph per layer, \(\mathcal G^t_{\ell_1}\) and \(\mathcal G^t_{\ell_2}\), whose edge widths represent the symmetric affinities \(s^t_{ij,l}\); the most distant pair at each layer receives no edge. Row-normalizing the affinity-weighted sample counts gives the aggregation matrices \(W^t_{\ell_1}\) and \(W^t_{\ell_2}\), where row \(i\) contains the weights with which client \(i\) combines the corresponding blocks of all clients; these weights are generally asymmetric because each row is normalized separately. The server returns each client its personalized model \(\theta_i^{t+1}\), whose units are colored according to the contributions of each client at each layer. The same pair of clients can therefore collaborate strongly at one layer and not at all at another.}
    \label{fig:aggregation_rule}
\end{figure}

Algorithm~\ref{alg:layerwise_aggregation} summarizes one round of LAGA. Each client trains its current model on its local data (line~\ref{alg:laga:local}) and uploads it together with its sample count (line~\ref{alg:laga:upload}). For each shared layer, the server stacks the activation patterns of the \(m\) probe inputs into a binary matrix \(A_{i,l}\) (line~\ref{alg:laga:patterns}), and the normalized Hamming distances between its rows form the disparity matrix \(Q_{i,l}\in[0,1]^{m\times m}\) (line~\ref{alg:laga:disparity}). Comparing these matrices across clients gives \(\mathbf d^t(i,j)[l]=\frac{1}{m}\|Q_{i,l}-Q_{j,l}\|_F\), the empirical divergence of Section~\ref{subsec:activation_geometry} (line~\ref{alg:laga:distance}). Lines~\ref{alg:laga:normalize}--\ref{alg:laga:aggregate} turn these distances into affinities, aggregation weights, and updated parameter blocks, as described above. The server then combines the aggregated shared blocks of each client with that client's own locally trained classifier and batch-normalization statistics (line~\ref{alg:laga:assemble}) and returns the resulting personalized model (line~\ref{alg:laga:download}). Figure~\ref{fig:aggregation_rule} illustrates this process for three clients: the server evaluates the uploaded models on the probe, builds a collaboration graph for each shared layer, and uses each graph to compute a personalized aggregation of the corresponding block.

LAGA requires the same communication per round as FedAvg: each client uploads its locally trained model and downloads its full personalized model. The full model is uploaded because the server needs each client's batch-normalization statistics to compute its activation patterns on the probe. The server stores the \(N\) locally trained models of the current round and performs three additional computations: a forward pass of each model on the \(m\) probe inputs, the disparity matrices, at a cost of \(O(m^2 q_l)\) per client and layer, and the pairwise comparisons between clients, at a cost of \(O(N^2 m^2)\) per layer. Both computations reduce to dense matrix operations that run efficiently on GPUs.
\subsection{Interpretation of the aggregation step}
\label{subsec:aggregation_properties}
Once the activation geometry has determined how much each client contributes to each block, it is natural to ask what the resulting mixing does to the client parameters. Although \(W_l^t\) is generally asymmetric, it inherits a simple structure from the symmetric affinities. Throughout this subsection we fix a layer \(l\) and a round \(t\), treat the weights of that round as constants, and write \(W=W_l^t\) with entries \(w_{ij}\). Let \(Z_i=\sum_{k\in V}n_k s_{ik,l}^t\) be the normalization denominator of client \(i\), \(\delta_i=n_iZ_i\), \(\pi_i=\delta_i/\sum_{k\in V}\delta_k\), and \(\Pi=\operatorname{diag}(\pi_1,\ldots,\pi_N)\). Writing \(X=\widetilde{\Theta}_l^{\,t+1}\) for the matrix whose rows \(X_i\) are the locally trained blocks, we measure their disagreement on the graph by the Dirichlet energy
\[
\mathcal R(X)=\tfrac12\operatorname{tr}\bigl(X^{\top}\Pi(I-W)X\bigr)=\tfrac14\sum_{i,j\in V}\pi_i w_{ij}\,\|X_i-X_j\|_2^2 .
\]

\begin{proposition}[One aggregation step]
\label{prop:aggregation}
For the weights of a fixed layer and round:
\begin{enumerate}
    \item \(W\) is the row normalization of the symmetric matrix \(C=[n_in_js_{ij,l}^t]_{i,j\in V}\), with \(\pi_iw_{ij}=\pi_jw_{ji}\); hence \(W\) is reversible with stationary distribution \(\bm\pi\).
    \item Aggregation preserves the \(\bm\pi\)-weighted mean of the blocks: \(\bm\pi^{\top}WX=\bm\pi^{\top}X\).
    \item Aggregation is a diagonally preconditioned gradient step on \(\mathcal R\) that does not increase it: \(WX=X-\Pi^{-1}\nabla\mathcal R(X)\) and \(\mathcal R(WX)\le\mathcal R(X)\).
\end{enumerate}
\end{proposition}

\begin{proof}
By Eq.~\eqref{eq:layerwise_aggregation}, \(\delta_iw_{ij}=n_in_js_{ij,l}^t=\delta_jw_{ji}\), which gives item~1; summing this detailed-balance identity over \(i\) gives \(\bm\pi^{\top}W=\bm\pi^{\top}\) and item~2. Differentiating \(\mathcal R\) with the weights fixed and using detailed balance gives \(\nabla\mathcal R(X)=\Pi(I-W)X\). The matrix \(S=\Pi^{1/2}W\Pi^{-1/2}\) is symmetric and similar to the row-stochastic \(W\), so its eigenvalues \(\lambda_k\) lie in \([-1,1]\). With \(Y=\Pi^{1/2}X\) and orthonormal eigenvectors \(u_k\) of \(S\), \(\mathcal R(X)=\tfrac12\sum_k(1-\lambda_k)\|u_k^{\top}Y\|_2^2\) and \(\mathcal R(WX)=\tfrac12\sum_k(1-\lambda_k)\lambda_k^2\|u_k^{\top}Y\|_2^2\le\mathcal R(X)\).
\end{proof}

These properties follow from reversibility and hold for any symmetric, nonnegative affinity matrix with positive weighted degrees\citep{levin2017markov,xiao2004fast,olfati2007consensus}. For LAGA, they show that each client forms an affinity- and sample-size-weighted average that includes its own block. The step preserves the degree-weighted mean and can reduce disagreement on the graph for that round.

The fixed-graph limit illustrates the cumulative effect of aggregation. With the positive self-weights used here, repeatedly mixing over a connected graph brings the shared blocks to their common degree-weighted mean. If the graph is disconnected, the same process takes place separately within each connected component. This gives a reference point for interpreting LAGA: each round applies one step of graph smoothing, after which clients continue training on their own data. Those local updates can reintroduce differences between the blocks and change how the models respond to the probe. The next round then estimates a new collaboration graph from those responses.

\section{Experiments}
\label{sec:experiments}

This section examines the two premises on which LAGA rests. The first is that activation-pattern distances reflect differences between the clients' data: clients that train on similar label distributions should obtain models that organize a common probe in a similar way at each layer. The second is that weighting the contributions of peers by these distances yields accurate personalized models. We address the first question in a controlled experiment on Digits~\citep{alpaydin1998digits} (Section~\ref{sec:digits}), in which we plant client groups with known label distributions and train the client models independently, so that any group structure in the distances arises from local training alone. We address the second in a benchmark of 72 image classification scenarios (Section~\ref{sec:results}), in which we compare LAGA with FedAvg and seven personalized baselines under different degrees of label skew, federation sizes, and aggregation schedules. Section~\ref{sec:setup} first describes the setup of this benchmark.
\subsection{Experimental setup}
\label{sec:setup}
In the main benchmark, we compare LAGA with FedAvg~\citep{mcmahan2017fedavg} and seven \ac{pfl} baselines: Ditto~\citep{li2021ditto}, FedALA~\citep{zhang2023fedala}, pFedGraph~\citep{ye2023pfedgraph}, pFedLA~\citep{ma2022pfedla}, FedAMP~\citep{huang2021fedamp}, FedBABU~\citep{oh2022fedbabu}, and FedRoD~\citep{chen2022fedrod}. We evaluate an image MLP\footnote{The image MLP flattens each input image and
passes it through three fully connected hidden layers of 512 units each, with ReLU activations, followed by a linear classifier.}, SmallCNN\footnote{SmallCNN uses two \(3\times3\) convolutional layers with 32 and 64 output channels, respectively. Each convolution is followed by ReLU and \(2\times2\) max pooling. The resulting feature map is flattened and passed through a fully connected layer of 128 ReLU units, followed by a linear classifier.}, VGG11~\citep{simonyan2015vgg}, and ResNet-18~\citep{he2016resnet} on MNIST~\citep{lecun1998gradient} and on both CIFAR-10 and CIFAR-100~\citep{krizhevsky2009tinyimages}. We also evaluate VGG11 and ResNet-18 on CINIC-10~\citep{darlow2018cinic10} and Tiny ImageNet~\citep{le2015tinyimagenet}. In all four architectures, we construct activation patterns from the post-ReLU outputs of the monitored modules, encoding each positive entry as 1 and each zero entry as 0. The server computes these patterns with each model in evaluation mode, so that the batch-normalization layers of ResNet-18 use the client's own running statistics. For convolutional outputs, we flatten the feature map so that each channel and spatial position contributes one bit. We monitor the three hidden ReLUs in the MLP, the two convolutional ReLUs before max pooling and the hidden fully connected ReLU in SmallCNN, and the eight convolutional and two hidden fully connected ReLUs in VGG11. In these architectures, the graph derived from each monitored output is used to aggregate the weights and biases of the convolutional or linear layer that feeds the corresponding ReLU. In ResNet-18, we monitor the output of each residual block after the residual addition and the final ReLU. The resulting graph is used to aggregate all trainable parameters in that block, including those of the projection branch where present. The graph of the first residual block is also used to aggregate the trainable parameters of the stem. In all architectures, the final classifier remains local, as do the batch-normalization buffers where present. 

We compare LAGA with the selected baselines on nine dataset--architecture pairs to assess how its performance varies with label heterogeneity, aggregation frequency, and the number of clients. We consider two levels of label heterogeneity, $\alpha\in\{0.1,1\}$, and two federation sizes, $N\in\{10,30\}$. For each setting, we compare two training schedules, $(R,E)\in\{(100,1),(20,5)\}$, where $R$ is the number of communication rounds and $E$ is the number of local epochs per round. Both schedules give each client 100 local epochs while varying how often the models are aggregated. For the vision benchmark, we partition each dataset’s original training split across clients using label-wise Dirichlet partitioning with concentration \(\alpha\). Each client partition is then randomly split into approximately 80\% training, 10\% validation, and 10\% test data. At the final communication round, we evaluate each client’s model on its own test split and average the resulting accuracies with equal weight per client. For FedAvg, each client evaluates the current global model without local fine-tuning. We then average this score across seeds. All the trainings use SGD with a fixed learning rate of $0.01$ and a batch size of 32 for local model training, while retaining their method-specific updates. This common protocol lets us compare how the methods respond to the same changes in the federated setting. We evaluated all baselines under a common local-training protocol, using fixed method-specific settings across benchmark scenarios. Where applicable, these settings were taken from the original publications.

For each vision benchmark run, the server constructs a common probe set of 400 synthetic images and reuses it across all communication rounds. Each client computes class frequencies and the first and second pixel moments for each class from its local training data. It clips each per-class row of these statistics to Euclidean norm \(\sqrt{d}\), where \(d\) is the number of input features, and perturbs it with the Gaussian mechanism before sending it to the server, splitting the privacy budget \((\varepsilon,\delta)=(1,10^{-5})\) equally across all released rows. By basic composition, the released statistics are \((1,10^{-5})\)-differentially private with respect to replacing one training example. The server combines the statistics in proportion to the clients’ training-set sizes, clips the class means to the normalized input range and the variances to nonnegative values, and samples each probe image from the resulting class-conditional Gaussian model with independent pixels, clipping pixel values to the normalized input range. LAGA uses the synthetic images as inputs when computing activation-pattern distances.

To assess whether the differences between methods are consistent across scenarios, we follow the procedure of \citet{demsar2006statistical} for comparing several methods over multiple datasets, treating each scenario as one dataset. The Friedman test checks whether all methods share the same mean rank (order from best performer to worst). If it rejects this hypothesis, we compare the mean rank of LAGA with that of each baseline and adjust the resulting \(p\)-values for the eight comparisons with the Holm procedure~\citep{holm1979simple}. Because ranks ignore the size of the accuracy differences, we also compare LAGA with each baseline through the Wilcoxon signed-rank test on the per-scenario accuracy differences, again with Holm correction. For the mean difference with each baseline, we report a 95\% confidence interval obtained by resampling the nine dataset--architecture combinations, since scenarios that share a dataset and an architecture are not independent.

We ran the federated simulations in parallel on a Slurm cluster with NVIDIA A100-SXM4 GPUs with 80~GB of memory, using Flower~\citep{beutel2020flower}, PyTorch~2.10.0~\citep{paszke2019pytorch}, torchvision~0.25.0, and Flower Datasets~0.6.1. The controlled Digits analysis used Python~3.12.3 and scikit-learn~1.9.1~\citep{pedregosa2011scikit}. The main benchmark used three random seeds, \(0\), \(43\), and \(2026\). For each method and configuration, we report the mean across the available runs. The code, experiment configurations, and per-run results are publicly available~\citep{percor2026lagacode}.
\subsection{Activation-pattern distances on Digits}
\label{sec:digits}
\begin{figure}[pos=htbp]
    \centering
    \includegraphics[width=\linewidth]{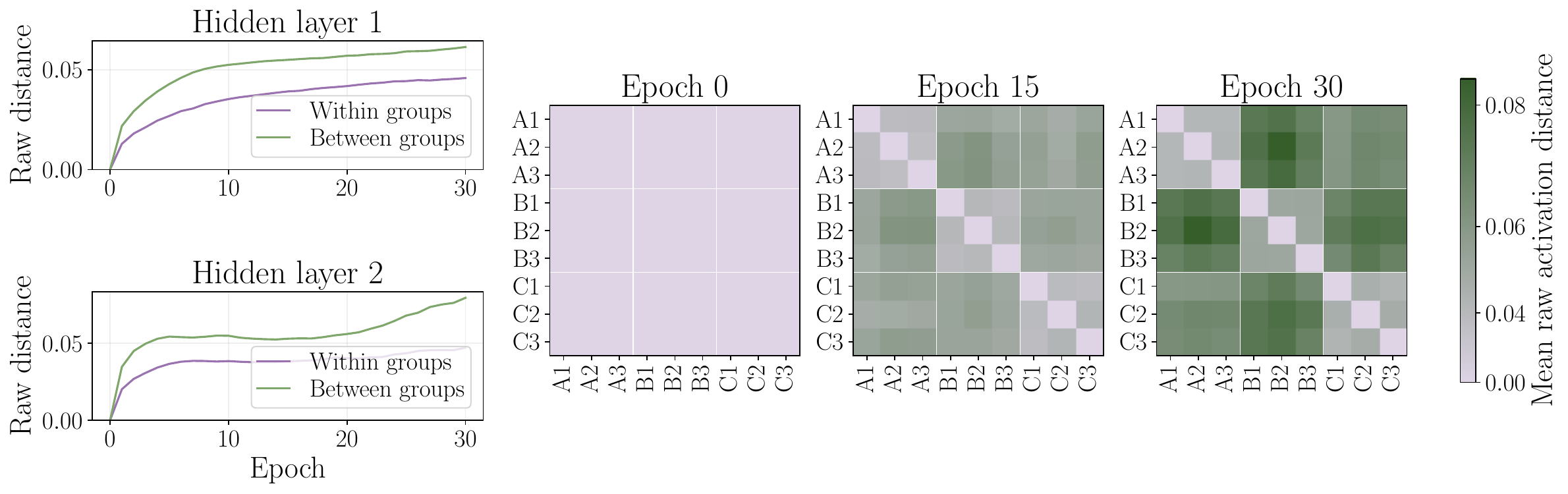}
    \caption{Evolution of activation-based client distances within and between the planted data-distribution groups. The heatmaps summarize the pairwise client distances at selected epochs, while the curves show the mean within-group and between-group distances for each hidden layer.}
    \label{fig:geometry-within-between}
\end{figure}

We first examine whether models trained on similar label distributions develop similar activation-pattern geometries. We use the Digits dataset~\citep{alpaydin1998digits} as distributed by scikit-learn, which contains 1,797 grayscale images of \(8\times8\) pixels. We assign nine clients to three groups of three, with preferred label sets \(S_A=\{0,1,2\}\), \(S_B=\{3,4,5\}\), and \(S_C=\{6,7,8,9\}\). For each client in group \(g\), we draw each training label uniformly from \(S_g\) with probability \(0.8\) and uniformly from the remaining classes with probability \(0.2\). For each drawn label, we sample an image with replacement from the corresponding class in that client's own source pool. The source pools are disjoint across clients, and each client keeps its sampled set of 120 examples fixed throughout training. Within each seed, all clients start from the same initialization and train their own MLP for 30 epochs without aggregation. Each MLP has two hidden layers of 64 ReLU units and is trained using SGD with a learning rate of \(0.05\) and a batch size of 32. We compare the activation patterns on a common, class-balanced probe of 200 held-out images, and repeat the experiment for the three previous stated seeds, reporting the average.

By the end of training, models from the same client group are closer on average than models from different groups in both hidden layers (Figure~\ref{fig:geometry-within-between}). The mean between-group distance is about \(33\%\) higher than the mean within-group distance in the first hidden layer and \(70\%\) higher in the second. One possible explanation for the larger gap in the second layer is that the first layer captures visual features shared across clients, whereas the second relies more on cues specific to the digits most common in each client's training set. The experiment measures how the models organize the probe inputs rather than which features they use, so this interpretation remains a hypothesis. The heatmaps show how this difference is distributed across client pairs, with smaller distances tending to form blocks that correspond to the three groups. As the models were trained independently, these results illustrate that the group structure is visible in the activation distances before those distances are used for aggregation.

To test whether the distances also recover the prescribed client groups, we apply average-linkage hierarchical clustering \citep{sokal1958statistical} to the final-epoch distance matrix of each hidden layer. We start with one cluster per client and, at each step, merge the two clusters with the smallest mean distance across pairs of clients drawn from the two clusters. We stop when three clusters remain, the true number of groups, which is known in this controlled setting, and compare their membership with the prescribed groups using the adjusted Rand index \citep{hubert1985comparing}. This index measures how often two partitions agree on whether pairs of clients belong to the same group, correcting for the agreement expected from random assignments with the same cluster sizes. An index of \(1\) means that the two partitions are identical regardless of how the clusters are named, and \(0\) is the expected value under random assignment. Averaged over the three seeds, the index is \(0.68\) for the first hidden layer and \(1.00\) for the second. Together, the within- and between-group distances and the clustering results indicate that activation-pattern distances capture the client groups defined by their training label distributions in this experiment. The group structure is clearer in the second hidden layer and emerges even though the client models are trained independently.

\subsection{Comparison with personalized baselines}
\label{sec:results}
\begin{table*}[t]
\centering
\caption{Summary of the 72 image classification scenarios. Wins count the scenarios in which a method achieves the highest final-round mean client test accuracy. Mean rank and Top~3 (\%) summarize performance across all scenarios. The signed gap $\overline{\Delta}_{\mathrm{Acc}}$ is the method's accuracy minus the winner's, in percentage points, averaged over scenarios in which the method did not win. Runtime is the mean wall-clock time of a method's runs divided by that of the FedAvg runs, over all available runs; bold marks the lowest value among the personalized methods.}
\label{tab:benchmark-vision-wins}
\small
\setlength{\tabcolsep}{5pt}
\begin{tabular}{@{}l *{3}{cc} c!{\hspace{2pt}\vrule width 0.4pt\hspace{1.5pt}\vrule width 0.4pt\hspace{2pt}} cccc@{}}
\toprule
 & \multicolumn{2}{c}{$\alpha$} & \multicolumn{2}{c}{$R\times E$}
 & \multicolumn{2}{c}{Clients} & Total & Mean rank & Top 3 & $\overline{\Delta}_{\mathrm{Acc}}$ & Runtime \\
\cmidrule(lr){2-3}\cmidrule(lr){4-5}\cmidrule(lr){6-7}
Method & $0.1$ & $1$ & $100\times1$ & $20\times5$ & 10 & 30 & Wins & $\downarrow$ & \% & pp & vs.\ FedAvg \\
\midrule
FedAvg   & 0 & 7 & 4 & 3 & 3 & 4 & 7 & 6.36 & 20.8 & -16.70 & - \\
Ditto    & 3 & 0 & 2 & 1 & 2 & 1 & 3 & 4.68 & 22.2 & -4.20 & $1.42\times$ \\
FedALA   & 5 & 2 & 1 & 6 & 5 & 2 & 7 & 3.28 & 62.5 & -3.10 & $1.19\times$ \\
pFedGraph& 3 & 0 & 0 & 3 & 3 & 0 & 3 & 3.78 & 44.4 & -3.19 & $1.11\times$ \\
pFedLA   & 0 & 1 & 1 & 0 & 1 & 0 & 1 & 7.64 & 6.9 & -18.33 & $\mathbf{1.06\times}$ \\
FedAMP   & 6 & 0 & 3 & 3 & 3 & 3 & 6 & 6.54 & 18.1 & -7.54 & $1.28\times$ \\
FedBABU  & 5 & 2 & 4 & 3 & 5 & 2 & 7 & 5.33 & 22.2 & -4.98 & $2.78\times$ \\
FedRoD   & 1 & 3 & 0 & 4 & 2 & 2 & 4 & 4.92 & 31.9 & -4.27 & $1.13\times$ \\
\midrule
\textbf{LAGA} & \textbf{13} & \textbf{21} & \textbf{21} & \textbf{13}
              & \textbf{12} & \textbf{22} & \textbf{34} & \textbf{2.47}
              & \textbf{70.8} & \textbf{-2.58} & $1.26\times$ \\
\bottomrule
\end{tabular}
\end{table*}

\begin{table*}[htbp]
\centering
\renewcommand{\thetable}{\arabic{table}a}
\ifdefined\theHtable
  \renewcommand{\theHtable}{\arabic{table}.a}
\fi
\caption{Final-round mean client test accuracy (\%) for $\alpha=0.1$.
Entries report mean $\pm$ sample standard deviation across seeds.
Column headers give the training schedule ($R\times E$) and the number of clients.
Bold marks the highest mean the highest mean in each scenario before rounding.}
\label{tab:benchmark-noniid-large}
\fontfamily{ptm}\fontsize{7}{9.2}\selectfont
\setlength{\tabcolsep}{1.8pt}
\setlength{\cmidrulekern}{1pt}
\setlength{\arrayrulewidth}{0.25pt}
\setlength{\dashlinedash}{2pt}
\setlength{\dashlinegap}{2pt}
\providecommand{\lagapairseparator}{\hspace{1pt}\vrule width 0.45pt\hspace{1.5pt}\vrule width 0.45pt\hspace{1pt}}
\begin{tabular}{@{}l@{\hspace{5pt}}c:c|c:c!{\lagapairseparator}c:c|c:c!{\lagapairseparator}c:c|c:c@{}}
\toprule
 & \multicolumn{4}{c!{\lagapairseparator}}{\textbf{MNIST / MLP}} & \multicolumn{4}{c!{\lagapairseparator}}{\textbf{CIFAR-10 / MLP}} & \multicolumn{4}{c}{\textbf{CIFAR-10 / SmallCNN}} \\
\cmidrule(lr){2-5}\cmidrule(lr){6-9}\cmidrule(lr){10-13}
 & \multicolumn{2}{c}{$100\times1$} & \multicolumn{2}{c!{\lagapairseparator}}{$20\times5$} & \multicolumn{2}{c}{$100\times1$} & \multicolumn{2}{c!{\lagapairseparator}}{$20\times5$} & \multicolumn{2}{c}{$100\times1$} & \multicolumn{2}{c}{$20\times5$} \\
\cmidrule(lr){2-3}\cmidrule(lr){4-5}\cmidrule(lr){6-7}\cmidrule(lr){8-9}\cmidrule(lr){10-11}\cmidrule(lr){12-13}
Method & 10 & 30 & 10 & 30 & 10 & 30 & 10 & 30 & 10 & 30 & 10 & 30 \\
\midrule
FedAvg & 93.9$\pm$0.7 & 91.3$\pm$1.6 & 92.0$\pm$3.8 & 90.1$\pm$2.2 & 48.3$\pm$4.5 & 42.9$\pm$3.6 & 46.9$\pm$4.5 & 41.4$\pm$4.2 & 61.7$\pm$3.7 & 51.2$\pm$3.6 & 60.2$\pm$4.0 & 50.4$\pm$2.3 \\
Ditto & \textbf{98.2}$\pm$0.5 & 95.7$\pm$1.1 & 98.2$\pm$0.4 & 92.4$\pm$1.0 & 80.6$\pm$3.4 & 77.2$\pm$3.4 & 80.6$\pm$5.4 & 77.7$\pm$4.5 & 86.2$\pm$2.9 & 79.9$\pm$2.6 & 86.1$\pm$5.6 & 78.6$\pm$2.7 \\
FedALA & 98.0$\pm$0.5 & 95.9$\pm$0.8 & \textbf{98.5}$\pm$0.6 & \textbf{96.6}$\pm$1.0 & 81.3$\pm$3.5 & 78.9$\pm$3.4 & \textbf{82.3}$\pm$3.9 & 79.7$\pm$2.5 & 86.5$\pm$2.7 & 82.2$\pm$4.0 & 88.1$\pm$4.7 & 82.3$\pm$3.0 \\
pFedGraph & 98.0$\pm$0.6 & 95.6$\pm$0.8 & 98.4$\pm$0.5 & 95.6$\pm$1.6 & 80.3$\pm$4.0 & 77.2$\pm$3.5 & 82.3$\pm$4.4 & 79.3$\pm$2.6 & 85.9$\pm$2.2 & 80.3$\pm$3.4 & \textbf{88.4}$\pm$4.1 & 81.0$\pm$2.7 \\
pFedLA & 93.9$\pm$0.6 & 90.8$\pm$1.1 & 91.9$\pm$2.2 & 89.6$\pm$1.4 & 51.4$\pm$3.1 & 41.4$\pm$2.2 & 49.6$\pm$3.7 & 40.6$\pm$4.0 & 60.4$\pm$2.5 & 48.2$\pm$2.3 & 58.6$\pm$3.0 & 48.3$\pm$2.3 \\
FedAMP & 97.4$\pm$1.1 & 94.7$\pm$2.2 & 97.5$\pm$1.2 & 94.7$\pm$2.2 & 79.7$\pm$5.4 & 75.8$\pm$5.0 & 79.5$\pm$5.3 & 75.9$\pm$4.5 & 85.4$\pm$4.4 & 78.1$\pm$4.7 & 85.5$\pm$4.9 & 79.4$\pm$3.9 \\
FedBABU & 97.5$\pm$1.0 & 95.4$\pm$0.6 & 98.0$\pm$1.0 & 95.9$\pm$0.6 & 80.5$\pm$4.7 & 74.7$\pm$2.7 & 80.9$\pm$4.6 & 74.9$\pm$3.8 & 85.9$\pm$4.5 & 79.4$\pm$1.6 & 86.4$\pm$4.2 & 79.3$\pm$3.7 \\
FedRoD & 98.2$\pm$0.4 & 96.1$\pm$1.2 & 98.3$\pm$0.6 & 96.1$\pm$1.2 & 80.9$\pm$4.5 & 78.2$\pm$3.6 & 82.0$\pm$4.5 & 78.6$\pm$2.4 & 86.0$\pm$3.1 & 81.4$\pm$3.8 & 87.7$\pm$5.0 & 81.9$\pm$2.7 \\
\midrule
LAGA & 98.1$\pm$0.6 & \textbf{96.5}$\pm$1.0 & 98.2$\pm$0.5 & 96.4$\pm$0.9 & \textbf{82.7}$\pm$3.9 & \textbf{79.7}$\pm$2.0 & 81.7$\pm$4.7 & \textbf{80.3}$\pm$2.8 & \textbf{88.0}$\pm$2.9 & \textbf{83.4}$\pm$1.5 & 87.2$\pm$3.7 & \textbf{84.6}$\pm$2.5 \\
\bottomrule
\end{tabular}
\par\vspace{7pt}
\begin{tabular}{@{}l@{\hspace{5pt}}c:c|c:c!{\lagapairseparator}c:c|c:c!{\lagapairseparator}c:c|c:c@{}}
\toprule
 & \multicolumn{4}{c!{\lagapairseparator}}{\textbf{CIFAR-100 / VGG11}} & \multicolumn{4}{c!{\lagapairseparator}}{\textbf{CIFAR-100 / ResNet-18}} & \multicolumn{4}{c}{\textbf{CINIC-10 / VGG11}} \\
\cmidrule(lr){2-5}\cmidrule(lr){6-9}\cmidrule(lr){10-13}
 & \multicolumn{2}{c}{$100\times1$} & \multicolumn{2}{c!{\lagapairseparator}}{$20\times5$} & \multicolumn{2}{c}{$100\times1$} & \multicolumn{2}{c!{\lagapairseparator}}{$20\times5$} & \multicolumn{2}{c}{$100\times1$} & \multicolumn{2}{c}{$20\times5$} \\
\cmidrule(lr){2-3}\cmidrule(lr){4-5}\cmidrule(lr){6-7}\cmidrule(lr){8-9}\cmidrule(lr){10-11}\cmidrule(lr){12-13}
Method & 10 & 30 & 10 & 30 & 10 & 30 & 10 & 30 & 10 & 30 & 10 & 30 \\
\midrule
FedAvg & 19.0$\pm$0.3 & 7.2$\pm$0.3 & 20.1$\pm$0.4 & 7.6$\pm$1.0 & 31.4$\pm$0.5 & 28.6$\pm$1.3 & 25.7$\pm$0.2 & 23.4$\pm$0.8 & 52.8$\pm$6.5 & 43.1$\pm$0.5 & 49.1$\pm$7.1 & 41.2$\pm$3.1 \\
Ditto & 37.6$\pm$1.1 & 23.4$\pm$2.3 & 39.2$\pm$1.9 & 24.2$\pm$0.5 & 50.5$\pm$2.7 & 49.4$\pm$3.3 & 45.4$\pm$2.3 & 43.8$\pm$1.0 & 82.3$\pm$2.2 & 78.1$\pm$4.4 & 82.4$\pm$4.9 & 74.1$\pm$5.7 \\
FedALA & 40.6$\pm$1.4 & 21.8$\pm$3.0 & 40.1$\pm$1.9 & 28.1$\pm$0.8 & 49.0$\pm$4.1 & 47.9$\pm$3.3 & 51.7$\pm$2.4 & \textbf{49.7}$\pm$1.8 & 83.3$\pm$5.6 & 78.6$\pm$4.2 & 84.4$\pm$4.9 & 79.2$\pm$4.0 \\
pFedGraph & 38.3$\pm$1.4 & 23.8$\pm$1.8 & 39.2$\pm$2.5 & 28.3$\pm$0.8 & 51.1$\pm$3.9 & 48.8$\pm$3.1 & 49.7$\pm$2.2 & 48.3$\pm$1.2 & 82.1$\pm$4.0 & 77.7$\pm$4.9 & \textbf{84.6}$\pm$4.9 & 77.9$\pm$4.2 \\
pFedLA & 19.1$\pm$0.7 & 7.0$\pm$0.3 & 20.2$\pm$0.9 & 7.4$\pm$0.7 & 27.0$\pm$1.0 & 22.9$\pm$0.9 & 20.0$\pm$0.8 & 16.7$\pm$0.4 & 55.4$\pm$5.4 & 37.3$\pm$1.5 & 51.0$\pm$4.1 & 36.2$\pm$2.7 \\
FedAMP & \textbf{47.7}$\pm$0.7 & \textbf{36.2}$\pm$1.5 & \textbf{47.1}$\pm$0.7 & \textbf{35.6}$\pm$0.7 & 44.8$\pm$1.2 & 42.9$\pm$1.9 & 43.4$\pm$2.0 & 42.2$\pm$1.5 & 80.7$\pm$4.0 & 75.9$\pm$4.9 & 80.3$\pm$7.0 & 74.8$\pm$5.2 \\
FedBABU & 36.1$\pm$1.1 & 22.9$\pm$1.9 & 37.3$\pm$2.0 & 26.2$\pm$1.6 & \textbf{55.1}$\pm$2.4 & 44.3$\pm$1.6 & \textbf{51.8}$\pm$1.8 & 44.2$\pm$2.7 & \textbf{83.6}$\pm$3.2 & 79.3$\pm$4.8 & 83.6$\pm$5.1 & 77.7$\pm$5.6 \\
FedRoD & 37.0$\pm$1.7 & 19.3$\pm$2.5 & 37.5$\pm$2.2 & 24.2$\pm$3.2 & 49.1$\pm$1.7 & 46.4$\pm$3.4 & 51.7$\pm$3.8 & 46.0$\pm$2.2 & 83.2$\pm$4.8 & 79.0$\pm$4.5 & 84.6$\pm$5.2 & \textbf{79.3}$\pm$4.1 \\
\midrule
LAGA & 47.1$\pm$0.8 & 31.0$\pm$1.8 & 44.2$\pm$1.8 & 33.0$\pm$0.9 & 52.3$\pm$1.7 & \textbf{52.7}$\pm$2.0 & 41.7$\pm$1.5 & 43.8$\pm$1.6 & 82.7$\pm$4.9 & \textbf{81.3}$\pm$3.2 & 78.5$\pm$2.7 & 79.1$\pm$3.3 \\
\bottomrule
\end{tabular}
\par\vspace{7pt}
\begin{tabular}{@{}l@{\hspace{5pt}}c:c|c:c!{\lagapairseparator}c:c|c:c!{\lagapairseparator}c:c|c:c@{}}
\toprule
 & \multicolumn{4}{c!{\lagapairseparator}}{\textbf{CINIC-10 / ResNet-18}} & \multicolumn{4}{c!{\lagapairseparator}}{\textbf{Tiny ImageNet / VGG11}} & \multicolumn{4}{c}{\textbf{Tiny ImageNet / ResNet-18}} \\
\cmidrule(lr){2-5}\cmidrule(lr){6-9}\cmidrule(lr){10-13}
 & \multicolumn{2}{c}{$100\times1$} & \multicolumn{2}{c!{\lagapairseparator}}{$20\times5$} & \multicolumn{2}{c}{$100\times1$} & \multicolumn{2}{c!{\lagapairseparator}}{$20\times5$} & \multicolumn{2}{c}{$100\times1$} & \multicolumn{2}{c}{$20\times5$} \\
\cmidrule(lr){2-3}\cmidrule(lr){4-5}\cmidrule(lr){6-7}\cmidrule(lr){8-9}\cmidrule(lr){10-11}\cmidrule(lr){12-13}
Method & 10 & 30 & 10 & 30 & 10 & 30 & 10 & 30 & 10 & 30 & 10 & 30 \\
\midrule
FedAvg & 43.8$\pm$4.6 & 42.4$\pm$1.3 & 41.6$\pm$3.9 & 39.1$\pm$1.4 & 18.7$\pm$0.6 & 4.4$\pm$0.3 & 17.7$\pm$1.2 & 5.7$\pm$0.3 & 31.5$\pm$1.0 & 21.9$\pm$0.3 & 21.4$\pm$0.6 & 20.2$\pm$0.7 \\
Ditto & 78.5$\pm$6.4 & 77.3$\pm$3.7 & 76.9$\pm$3.1 & 74.4$\pm$3.6 & 31.1$\pm$2.9 & 16.2$\pm$1.0 & 29.7$\pm$3.6 & 17.6$\pm$0.4 & \textbf{44.7}$\pm$3.2 & 40.3$\pm$0.5 & 29.1$\pm$3.2 & \textbf{39.3}$\pm$0.5 \\
FedALA & 80.2$\pm$7.2 & 72.0$\pm$7.7 & 80.3$\pm$6.8 & 78.9$\pm$4.8 & 33.5$\pm$2.9 & 17.3$\pm$1.0 & 31.2$\pm$3.7 & 22.4$\pm$0.9 & 35.7$\pm$4.3 & 42.3$\pm$0.3 & \textbf{42.1}$\pm$3.7 & 37.6$\pm$0.5 \\
pFedGraph & 77.4$\pm$6.7 & 72.7$\pm$6.9 & \textbf{82.3}$\pm$5.4 & 76.5$\pm$3.9 & 32.2$\pm$2.5 & 17.1$\pm$1.0 & 29.4$\pm$5.2 & 22.5$\pm$1.0 & 44.1$\pm$3.5 & 39.9$\pm$0.6 & 39.0$\pm$3.3 & 37.3$\pm$0.5 \\
pFedLA & 28.0$\pm$4.9 & 26.5$\pm$0.3 & 21.2$\pm$3.1 & 21.7$\pm$0.7 & 18.4$\pm$0.7 & 4.3$\pm$0.2 & 18.3$\pm$0.8 & 5.6$\pm$0.2 & 26.5$\pm$1.0 & 17.5$\pm$0.5 & 13.0$\pm$0.3 & 14.1$\pm$0.6 \\
FedAMP & 80.7$\pm$6.5 & 76.5$\pm$3.1 & 80.7$\pm$6.2 & 76.0$\pm$3.4 & 34.3$\pm$0.7 & \textbf{25.3}$\pm$0.5 & \textbf{33.9}$\pm$1.0 & 25.0$\pm$1.7 & 28.7$\pm$2.1 & 27.4$\pm$0.5 & 29.3$\pm$2.9 & 28.4$\pm$0.7 \\
FedBABU & \textbf{82.1}$\pm$5.4 & 77.4$\pm$4.6 & 81.5$\pm$4.5 & \textbf{79.0}$\pm$5.7 & 28.3$\pm$2.6 & 16.8$\pm$1.7 & 27.2$\pm$1.1 & 20.0$\pm$0.8 & 40.7$\pm$1.5 & 34.3$\pm$1.0 & 40.1$\pm$3.8 & 36.7$\pm$1.0 \\
FedRoD & 78.6$\pm$8.6 & 74.7$\pm$6.6 & 80.1$\pm$7.8 & 78.7$\pm$4.4 & 30.3$\pm$1.6 & 15.1$\pm$0.2 & 24.3$\pm$3.7 & 19.5$\pm$0.5 & 41.2$\pm$5.2 & 37.8$\pm$0.1 & 39.0$\pm$4.5 & 36.2$\pm$1.2 \\
\midrule
LAGA & 81.2$\pm$5.7 & \textbf{80.0}$\pm$3.9 & 76.8$\pm$6.5 & 77.3$\pm$3.6 & \textbf{41.5}$\pm$1.5 & 24.3$\pm$0.4 & 33.5$\pm$0.7 & \textbf{27.0}$\pm$1.3 & 44.4$\pm$0.9 & \textbf{45.5}$\pm$0.7 & 30.4$\pm$0.2 & 35.6$\pm$1.1 \\
\bottomrule
\end{tabular}
\par\smallskip\footnotesize

\end{table*}

\begin{table*}[htbp]
\centering
\renewcommand{\thetable}{\arabic{table}b}
\ifdefined\theHtable
  \renewcommand{\theHtable}{\arabic{table}.b}
\fi
\addtocounter{table}{-1}
\caption{Final-round mean client test accuracy (\%) for $\alpha=1$.
Entries report mean $\pm$ sample standard deviation across seeds.
Column headers give the training schedule ($R\times E$) and the number of clients.
Bold marks the highest mean in each scenario before rounding.}
\label{tab:benchmark-noniid-large-b}
\fontfamily{ptm}\fontsize{7}{9.2}\selectfont
\setlength{\tabcolsep}{1.8pt}
\setlength{\cmidrulekern}{1pt}
\setlength{\arrayrulewidth}{0.25pt}
\setlength{\dashlinedash}{2pt}
\setlength{\dashlinegap}{2pt}
\providecommand{\lagapairseparator}{\hspace{1pt}\vrule width 0.45pt\hspace{1.5pt}\vrule width 0.45pt\hspace{1pt}}
\begin{tabular}{@{}l@{\hspace{5pt}}c:c|c:c!{\lagapairseparator}c:c|c:c!{\lagapairseparator}c:c|c:c@{}}
\toprule
 & \multicolumn{4}{c!{\lagapairseparator}}{\textbf{MNIST / MLP}} & \multicolumn{4}{c!{\lagapairseparator}}{\textbf{CIFAR-10 / MLP}} & \multicolumn{4}{c}{\textbf{CIFAR-10 / SmallCNN}} \\
\cmidrule(lr){2-5}\cmidrule(lr){6-9}\cmidrule(lr){10-13}
 & \multicolumn{2}{c}{$100\times1$} & \multicolumn{2}{c!{\lagapairseparator}}{$20\times5$} & \multicolumn{2}{c}{$100\times1$} & \multicolumn{2}{c!{\lagapairseparator}}{$20\times5$} & \multicolumn{2}{c}{$100\times1$} & \multicolumn{2}{c}{$20\times5$} \\
\cmidrule(lr){2-3}\cmidrule(lr){4-5}\cmidrule(lr){6-7}\cmidrule(lr){8-9}\cmidrule(lr){10-11}\cmidrule(lr){12-13}
Method & 10 & 30 & 10 & 30 & 10 & 30 & 10 & 30 & 10 & 30 & 10 & 30 \\
\midrule
FedAvg & \textbf{97.4}$\pm$0.3 & 94.5$\pm$0.1 & 97.2$\pm$0.1 & 94.4$\pm$0.1 & 53.0$\pm$0.9 & 47.0$\pm$0.9 & 52.3$\pm$0.3 & 48.1$\pm$0.9 & 66.2$\pm$1.7 & 56.2$\pm$0.9 & 65.5$\pm$0.9 & 56.3$\pm$0.9 \\
Ditto & 96.9$\pm$0.9 & 94.2$\pm$0.3 & 95.0$\pm$3.6 & 93.0$\pm$0.4 & 57.8$\pm$1.2 & 54.0$\pm$0.4 & 54.8$\pm$2.4 & 53.5$\pm$0.7 & 69.6$\pm$1.4 & 59.4$\pm$1.9 & 66.4$\pm$1.5 & 57.7$\pm$2.0 \\
FedALA & 96.4$\pm$1.4 & 94.4$\pm$0.2 & 97.2$\pm$0.3 & 93.5$\pm$0.9 & 57.4$\pm$1.5 & 54.7$\pm$0.5 & 56.1$\pm$2.1 & 54.1$\pm$1.4 & \textbf{69.9}$\pm$0.8 & 60.5$\pm$1.8 & 67.0$\pm$2.9 & 59.5$\pm$1.1 \\
pFedGraph & 96.2$\pm$1.3 & 94.1$\pm$0.4 & 97.2$\pm$0.3 & 93.4$\pm$1.0 & 57.6$\pm$1.2 & 54.2$\pm$0.3 & 56.2$\pm$2.0 & 54.2$\pm$1.6 & 69.0$\pm$1.5 & 59.7$\pm$1.8 & 67.0$\pm$3.0 & 59.1$\pm$1.6 \\
pFedLA & 97.2$\pm$0.2 & 94.1$\pm$0.2 & 97.2$\pm$0.2 & 93.9$\pm$0.2 & 53.8$\pm$1.0 & 45.9$\pm$0.7 & 53.2$\pm$0.8 & 47.3$\pm$0.9 & 66.0$\pm$1.4 & 55.3$\pm$0.5 & 65.5$\pm$1.3 & 55.3$\pm$1.0 \\
FedAMP & 94.4$\pm$0.1 & 90.9$\pm$0.2 & 94.5$\pm$0.3 & 90.7$\pm$0.1 & 49.6$\pm$2.3 & 44.9$\pm$1.6 & 49.5$\pm$2.5 & 45.2$\pm$1.8 & 59.9$\pm$1.3 & 51.8$\pm$0.3 & 59.9$\pm$1.4 & 52.2$\pm$0.9 \\
FedBABU & 95.9$\pm$0.3 & 90.9$\pm$1.4 & 96.1$\pm$0.2 & 90.5$\pm$1.3 & 54.8$\pm$1.5 & 48.0$\pm$1.0 & 55.6$\pm$1.1 & 50.7$\pm$0.5 & 63.1$\pm$0.9 & 55.3$\pm$0.5 & 64.1$\pm$0.4 & 56.1$\pm$0.7 \\
FedRoD & 96.1$\pm$1.4 & 93.8$\pm$0.3 & 96.9$\pm$0.5 & 93.0$\pm$0.9 & 56.9$\pm$1.4 & 53.9$\pm$0.5 & 55.3$\pm$2.2 & 53.3$\pm$1.3 & 68.3$\pm$1.5 & 58.7$\pm$2.0 & 66.0$\pm$2.7 & 57.9$\pm$1.0 \\
\midrule
LAGA & 97.3$\pm$0.2 & \textbf{94.6}$\pm$0.2 & \textbf{97.4}$\pm$0.1 & \textbf{94.5}$\pm$0.1 & \textbf{60.1}$\pm$1.1 & \textbf{55.8}$\pm$1.1 & \textbf{59.3}$\pm$1.6 & \textbf{57.0}$\pm$1.0 & 69.8$\pm$1.2 & \textbf{62.3}$\pm$0.1 & \textbf{68.1}$\pm$0.9 & \textbf{62.2}$\pm$0.2 \\
\bottomrule
\end{tabular}
\par\vspace{7pt}
\begin{tabular}{@{}l@{\hspace{5pt}}c:c|c:c!{\lagapairseparator}c:c|c:c!{\lagapairseparator}c:c|c:c@{}}
\toprule
 & \multicolumn{4}{c!{\lagapairseparator}}{\textbf{CIFAR-100 / VGG11}} & \multicolumn{4}{c!{\lagapairseparator}}{\textbf{CIFAR-100 / ResNet-18}} & \multicolumn{4}{c}{\textbf{CINIC-10 / VGG11}} \\
\cmidrule(lr){2-5}\cmidrule(lr){6-9}\cmidrule(lr){10-13}
 & \multicolumn{2}{c}{$100\times1$} & \multicolumn{2}{c!{\lagapairseparator}}{$20\times5$} & \multicolumn{2}{c}{$100\times1$} & \multicolumn{2}{c!{\lagapairseparator}}{$20\times5$} & \multicolumn{2}{c}{$100\times1$} & \multicolumn{2}{c}{$20\times5$} \\
\cmidrule(lr){2-3}\cmidrule(lr){4-5}\cmidrule(lr){6-7}\cmidrule(lr){8-9}\cmidrule(lr){10-11}\cmidrule(lr){12-13}
Method & 10 & 30 & 10 & 30 & 10 & 30 & 10 & 30 & 10 & 30 & 10 & 30 \\
\midrule
FedAvg & 24.2$\pm$0.9 & 4.2$\pm$1.9 & 24.4$\pm$0.5 & 7.2$\pm$0.7 & 35.2$\pm$0.2 & \textbf{31.4}$\pm$0.5 & 31.4$\pm$0.3 & \textbf{26.8}$\pm$1.6 & 60.6$\pm$0.6 & 48.1$\pm$1.3 & 57.6$\pm$0.9 & 48.2$\pm$1.4 \\
Ditto & 23.8$\pm$1.7 & 6.5$\pm$2.1 & 23.0$\pm$0.5 & 7.7$\pm$1.2 & 33.8$\pm$1.5 & 30.5$\pm$0.8 & 28.9$\pm$0.9 & 22.7$\pm$1.9 & 63.8$\pm$1.7 & 50.7$\pm$2.6 & 58.9$\pm$2.8 & 51.5$\pm$0.8 \\
FedALA & 23.5$\pm$1.5 & 6.6$\pm$2.3 & 21.8$\pm$1.0 & 9.4$\pm$1.8 & 32.7$\pm$1.2 & 30.0$\pm$1.2 & 33.4$\pm$1.5 & 26.2$\pm$2.0 & 60.5$\pm$3.9 & 51.3$\pm$2.2 & \textbf{63.0}$\pm$1.7 & 53.1$\pm$3.4 \\
pFedGraph & 24.3$\pm$1.8 & 9.1$\pm$1.3 & 21.8$\pm$1.3 & 10.1$\pm$1.5 & 32.6$\pm$1.2 & 30.2$\pm$0.8 & 31.1$\pm$1.7 & 26.2$\pm$1.6 & 61.7$\pm$3.8 & 50.7$\pm$2.7 & 62.8$\pm$1.9 & 53.0$\pm$3.2 \\
pFedLA & 23.7$\pm$1.2 & 3.8$\pm$2.1 & 24.4$\pm$0.6 & 6.7$\pm$0.7 & 31.0$\pm$0.5 & 29.4$\pm$0.4 & 25.6$\pm$1.3 & 21.8$\pm$1.6 & 61.7$\pm$0.6 & 46.7$\pm$1.3 & 57.5$\pm$0.6 & 46.8$\pm$1.5 \\
FedAMP & 20.8$\pm$0.5 & 10.4$\pm$1.1 & 20.2$\pm$0.9 & 11.0$\pm$1.5 & 21.3$\pm$1.1 & 17.3$\pm$0.8 & 21.9$\pm$0.5 & 17.3$\pm$1.5 & 54.2$\pm$2.7 & 46.5$\pm$1.2 & 54.2$\pm$2.2 & 47.3$\pm$1.2 \\
FedBABU & 19.8$\pm$1.9 & 6.1$\pm$1.8 & 18.8$\pm$1.1 & 7.7$\pm$0.9 & 34.4$\pm$2.9 & 24.7$\pm$1.1 & 31.7$\pm$1.5 & 24.6$\pm$1.1 & 62.3$\pm$3.4 & 51.6$\pm$1.8 & 61.5$\pm$2.7 & 49.9$\pm$1.0 \\
FedRoD & 19.6$\pm$1.4 & 5.2$\pm$1.3 & 18.6$\pm$0.5 & 5.9$\pm$1.6 & 32.5$\pm$1.5 & 27.4$\pm$1.4 & \textbf{33.5}$\pm$1.2 & 25.1$\pm$2.3 & 60.7$\pm$2.3 & 49.5$\pm$2.3 & 62.6$\pm$1.6 & 51.1$\pm$2.6 \\
\midrule
LAGA & \textbf{26.4}$\pm$0.7 & \textbf{10.4}$\pm$1.3 & \textbf{26.1}$\pm$0.5 & \textbf{11.8}$\pm$1.0 & \textbf{36.1}$\pm$1.2 & 29.4$\pm$0.9 & 29.4$\pm$1.3 & 25.0$\pm$0.7 & \textbf{65.6}$\pm$0.7 & \textbf{58.1}$\pm$1.3 & 62.3$\pm$0.6 & \textbf{58.6}$\pm$1.2 \\
\bottomrule
\end{tabular}
\par\vspace{7pt}
\begin{tabular}{@{}l@{\hspace{5pt}}c:c|c:c!{\lagapairseparator}c:c|c:c!{\lagapairseparator}c:c|c:c@{}}
\toprule
 & \multicolumn{4}{c!{\lagapairseparator}}{\textbf{CINIC-10 / ResNet-18}} & \multicolumn{4}{c!{\lagapairseparator}}{\textbf{Tiny ImageNet / VGG11}} & \multicolumn{4}{c}{\textbf{Tiny ImageNet / ResNet-18}} \\
\cmidrule(lr){2-5}\cmidrule(lr){6-9}\cmidrule(lr){10-13}
 & \multicolumn{2}{c}{$100\times1$} & \multicolumn{2}{c!{\lagapairseparator}}{$20\times5$} & \multicolumn{2}{c}{$100\times1$} & \multicolumn{2}{c!{\lagapairseparator}}{$20\times5$} & \multicolumn{2}{c}{$100\times1$} & \multicolumn{2}{c}{$20\times5$} \\
\cmidrule(lr){2-3}\cmidrule(lr){4-5}\cmidrule(lr){6-7}\cmidrule(lr){8-9}\cmidrule(lr){10-11}\cmidrule(lr){12-13}
Method & 10 & 30 & 10 & 30 & 10 & 30 & 10 & 30 & 10 & 30 & 10 & 30 \\
\midrule
FedAvg & 53.7$\pm$0.9 & 52.9$\pm$0.6 & 53.2$\pm$0.7 & 50.0$\pm$0.2 & 23.0$\pm$0.2 & 4.3$\pm$0.2 & \textbf{20.9}$\pm$1.0 & 4.9$\pm$0.3 & \textbf{36.3}$\pm$0.9 & \textbf{23.9}$\pm$0.6 & 24.5$\pm$0.7 & \textbf{23.5}$\pm$0.4 \\
Ditto & 54.6$\pm$4.0 & 55.1$\pm$1.5 & 54.9$\pm$4.0 & 50.6$\pm$1.7 & 19.6$\pm$1.5 & 4.9$\pm$0.4 & 18.2$\pm$2.1 & 5.3$\pm$0.3 & 32.1$\pm$3.0 & 21.9$\pm$0.6 & 13.7$\pm$2.3 & 20.1$\pm$0.4 \\
FedALA & 58.0$\pm$4.4 & 47.4$\pm$2.3 & 57.8$\pm$3.0 & 55.3$\pm$2.0 & 19.5$\pm$1.5 & 5.0$\pm$0.4 & 15.3$\pm$2.1 & 6.1$\pm$0.2 & 30.4$\pm$3.1 & 21.6$\pm$0.7 & 23.1$\pm$2.0 & 20.1$\pm$0.4 \\
pFedGraph & 56.2$\pm$4.1 & 48.3$\pm$2.1 & 56.7$\pm$3.4 & 54.3$\pm$1.7 & 19.9$\pm$1.7 & 5.3$\pm$0.4 & 14.8$\pm$2.3 & 6.2$\pm$0.1 & 31.8$\pm$3.0 & 21.8$\pm$0.7 & 22.1$\pm$2.1 & 20.0$\pm$0.3 \\
pFedLA & 43.2$\pm$3.8 & 43.3$\pm$1.9 & 43.0$\pm$2.8 & 37.8$\pm$2.2 & \textbf{23.1}$\pm$0.4 & 4.4$\pm$0.3 & 20.9$\pm$0.9 & 4.8$\pm$0.3 & 30.6$\pm$0.3 & 21.7$\pm$0.4 & 15.2$\pm$0.6 & 18.7$\pm$0.7 \\
FedAMP & 49.1$\pm$4.9 & 44.4$\pm$1.8 & 49.7$\pm$3.3 & 44.5$\pm$1.0 & 14.2$\pm$0.1 & 5.8$\pm$0.3 & 13.6$\pm$0.5 & 5.8$\pm$0.6 & 12.0$\pm$2.3 & 7.6$\pm$0.5 & 12.0$\pm$1.1 & 7.9$\pm$0.5 \\
FedBABU & 55.1$\pm$3.2 & \textbf{58.1}$\pm$1.1 & 55.7$\pm$4.8 & 54.6$\pm$1.5 & 12.0$\pm$0.7 & 3.9$\pm$0.3 & 10.9$\pm$1.1 & 4.4$\pm$0.5 & 26.9$\pm$1.0 & 15.8$\pm$0.3 & \textbf{25.3}$\pm$2.4 & 15.9$\pm$0.6 \\
FedRoD & 58.3$\pm$4.0 & 47.5$\pm$2.4 & \textbf{57.9}$\pm$3.8 & \textbf{55.9}$\pm$1.0 & 15.0$\pm$1.1 & 3.6$\pm$0.6 & 12.2$\pm$2.0 & 4.2$\pm$0.4 & 28.5$\pm$2.8 & 18.9$\pm$0.9 & 21.5$\pm$3.1 & 17.7$\pm$0.0 \\
\midrule
LAGA & \textbf{60.0}$\pm$1.1 & 56.8$\pm$0.9 & 56.4$\pm$2.3 & 53.9$\pm$1.7 & 22.3$\pm$0.6 & \textbf{6.7}$\pm$0.4 & 16.7$\pm$0.4 & \textbf{7.3}$\pm$0.4 & 33.6$\pm$0.8 & 21.4$\pm$0.3 & 19.8$\pm$0.7 & 19.8$\pm$0.4 \\
\bottomrule
\end{tabular}
\par\smallskip\footnotesize
\end{table*}

\begin{table}[t]
\centering
\caption{Paired comparison of LAGA with each baseline over the 72 image classification scenarios. $\Delta_{\mathrm{Acc}}$ is LAGA's mean accuracy minus the baseline's, in percentage points. The 95\% confidence interval is obtained by resampling the nine dataset--architecture combinations (20,000 bootstrap samples). W/L counts the scenarios in which LAGA is better or worse than the baseline. The $p$-values come from a Wilcoxon signed-rank test with Holm correction and are below 0.001 for every baseline.}
\label{tab:paired}
\small
\begin{tabular}{@{}lrcrc@{}}
\toprule
Baseline & $\Delta_{\mathrm{Acc}}$ (pp) & 95\% CI & W/L & $p$ \\
\midrule
FedALA    & 1.44  & [0.34, 2.62]   & 49/23 & $2.7\times10^{-4}$ \\
pFedGraph & 1.70  & [0.58, 2.81]   & 54/18 & $1.9\times10^{-5}$ \\
Ditto     & 2.66  & [1.72, 3.70]   & 62/10 & $4.0\times10^{-9}$ \\
FedRoD    & 2.68  & [1.13, 4.53]   & 53/19 & $2.7\times10^{-6}$ \\
FedBABU   & 3.14  & [1.51, 4.78]   & 58/14 & $9.5\times10^{-7}$ \\
FedAMP    & 5.55  & [3.40, 7.75]   & 63/9  & $7.1\times10^{-10}$ \\
FedAvg    & 13.71 & [9.28, 18.00]  & 62/10 & $2.1\times10^{-10}$ \\
pFedLA    & 16.71 & [11.43, 22.45] & 69/3  & $4.4\times10^{-12}$ \\
\bottomrule
\end{tabular}
\end{table}
Table~\ref{tab:benchmark-vision-wins} summarizes the comparison across scenarios. For each method, it reports the number of first-place finishes, the mean rank, and the percentage of scenarios in which it ranks among the top three. It also reports the mean signed accuracy gap to the winner, in percentage points, over the scenarios in which the method did not finish first, and its running time relative to FedAvg. Tables~\ref{tab:benchmark-noniid-large},~Dime e\ref{tab:benchmark-noniid-large-b} then shows the final-round test accuracies for each scenario, with the highest mean in each scenario highlighted in bold before rounding. Finally, Table~\ref{tab:paired} compares LAGA with each baseline scenario by scenario.

Table~\ref{tab:benchmark-vision-wins} shows that LAGA achieved the highest final-round mean client test accuracy in 34 of the 72 vision scenarios. FedAvg, FedALA, and FedBABU tied for the next highest win count, with seven first-place finishes each. LAGA also achieved the best mean rank (2.47 compared with 3.28 for FedALA) and placed among the top three methods in 51 scenarios (70.8\%). The Friedman test rejected the hypothesis that all methods share the same mean rank (\(\chi^2(8)=213.7\), \(p<0.001\)), and in the post-hoc comparison LAGA's mean rank was significantly lower than that of every baseline except FedALA (adjusted \(p=0.078\)). Its lead in rank over FedALA is therefore not statistically established. In the 38 scenarios it did not win, LAGA finished an average of 2.58 percentage points behind the winner. This was the smallest mean gap among the nine methods, with each method's gap averaged over the scenarios it lost.

In four scenarios, VGG11 on CIFAR-100 and Tiny ImageNet with \(\alpha=1\) and 30 clients, every method stays below 12\% accuracy, which suggests that the common training budget is insufficient for this architecture in these settings. We keep these scenarios in the comparison because all methods were trained under the same budget, so their results still show how much each method achieves when training is limited, although differences at such low accuracies are more sensitive to random variation. LAGA has the highest accuracy in all four, but by small absolute margins; excluding them, it wins 30 of the remaining 68 scenarios. LAGA achieved the highest win count at both levels of heterogeneity, with more first-place finishes at $\alpha=1$ than at $\alpha=0.1$. We hypothesize that this difference is related to how the local label distributions shape the partitions learned at each layer. With moderate label skew, clients may still learn many of the same class distinctions, so similar partitions on the probe can indicate that the corresponding layers have learned features useful to both clients. Under stronger label skew, the partitions may reflect different class distinctions, making similarity on the probe a less reliable indicator of whether sharing the corresponding parameters will help. We did not measure the overlap between client label distributions directly, and the difference in win counts may also reflect how the strength of the baselines changes with the level of heterogeneity.

LAGA won 21 of the 36 scenarios with the $100\times1$ schedule and 13 with $20\times5$. Across the 36 pairs of scenarios that differ only in the schedule, aggregating after every local epoch improved LAGA's accuracy by 2.89 percentage points on average, whereas the strongest baseline in each scenario improved by 0.83 points, so LAGA's margin over it increased by 2.06 points. One possible explanation is that LAGA refreshes its collaboration weights whenever it aggregates: with shorter intervals between aggregations, clients train for fewer epochs before LAGA reassesses which peers are useful at each layer. LAGA also won 22 of the 36 scenarios with 30 clients and 12 with 10 clients. Across the 36 pairs of scenarios that differ only in the number of clients, increasing the federation size from 10 to 30 reduced LAGA's accuracy by 4.99 percentage points on average, while the strongest baseline in each scenario lost 6.30 points. LAGA's relative performance therefore improved because its accuracy degraded less as the federation grew. A larger federation gives each client more potential collaborators, which may help LAGA find useful peers for individual layers as the training data are spread across more clients.

FedALA came closest to LAGA in top-three finishes, making the top three in 45 of 72 scenarios, compared with 51 for LAGA. The larger difference was how often those finishes were wins: LAGA placed first in 34 of its 51 top-three finishes, compared with 7 of 45 for FedALA. LAGA also finished within one percentage point of the highest accuracy in 49 of the 72 scenarios (68.1\%), compared with 24 (33.3\%) for FedALA; these counts include first-place finishes for both methods. Table~\ref{tab:paired} shows that LAGA's mean accuracy exceeded that of every baseline, with 95\% confidence intervals that exclude zero, and the Wilcoxon signed-rank test rejected equal performance against each baseline after Holm correction (\(p<0.001\)). Unlike the difference in mean rank, the accuracy difference with FedALA, 1.44 percentage points, is therefore statistically supported. Because LAGA keeps each client's classifier and batch-normalization statistics local, part of its advantage over FedAvg may come from this form of personalization alone. The comparison with FedBABU and FedRoD, which also personalize the classifier, suggests that it is not the only factor: LAGA outperformed them in 58 and 53 of the 72 scenarios, with mean differences of 3.14 and 2.68 percentage points. pFedLA remained close to FedAvg in most scenarios. We used the hypernetwork configuration reported by its authors~\citep{ma2022pfedla} in all scenarios, without adapting it to each setting. aThis suggests that pFedLA may need its hypernetworks to be tuned for each setting before its aggregation departs from uniform weighting.

Tables~\ref{tab:benchmark-noniid-large},~\ref{tab:benchmark-noniid-large-b} shows that LAGA achieved the highest accuracy in seven of the eight CIFAR-10 scenarios with the MLP and in six of eight with SmallCNN. With the MLP at $\alpha=1$, its margin over the strongest baseline ranged from 1.11 to 3.09 percentage points across both federation sizes and training schedules. The gains with both a fully connected and a convolutional architecture suggest that this way of choosing collaborators is not tied to a single kind of representation.

The comparison on CIFAR-100 illustrates the other side of this dependence on the learned representations. With $\alpha=0.1$, 30 clients, and the $100\times1$ schedule, LAGA trailed FedAMP by 5.27 percentage points with VGG11 and led Ditto by 3.29 points with ResNet-18. The client label distributions are fixed in this comparison, but the two architectures can learn different ways of organizing the same probe inputs. A pair of clients may receive substantial weight in one network and little weight in the other, depending on the geometry of the corresponding layers. The reversal suggests that the usefulness of geometry-based collaboration depends on how the architecture represents the inputs under a given partition.

The schedule comparison on Tiny ImageNet shows how this dependence can also play out during training. With ResNet-18, $\alpha=0.1$, and 30 clients, LAGA reached 45.47\% with $100\times1$ and 35.58\% with $20\times5$. Its margin over the strongest baseline changed from $+3.12$ to $-3.77$ percentage points. This reversal illustrates the schedule effect observed in Table~\ref{tab:benchmark-vision-wins} for a fixed dataset, architecture, label partition, and federation size. It is consistent with the hypothesis that more frequent updates of the collaboration weights can help LAGA. In this comparison, those updates also coincide with more frequent model averaging, so the two effects cannot be isolated.

\section{Conclusions and future work}
\label{sec:conclusion}
We introduced LAGA, a personalized federated learning method that uses activation-pattern geometry to decide which clients contribute to each shared layer. For a fixed collaboration graph, we made explicit that a single aggregation step preserves the degree-weighted mean of the client parameters and does not increase their disagreement energy. In a controlled experiment on Digits, the proposed distances recovered client groups defined by their label distributions, with clearer separation in the deeper hidden layer.

In the vision benchmark, LAGA ranked first in 34 of 72 scenarios and placed among the top three methods in 51, giving it the best mean rank of the nine methods evaluated. Its advantage over the strongest baselines was most consistent at $\alpha=1$. The detailed comparisons also showed that the gains depend on the architecture and the training schedule. On CIFAR-10, LAGA performed well with both an MLP and a SmallCNN, while on CIFAR-100 the choice between VGG11 and ResNet-18 could change which method performed best under the same partition.

LAGA won more often when aggregation took place after each local epoch. This schedule also refreshed the collaboration weights more frequently, leaving open how much each of these changes contributed to the result. Varying the two frequencies independently would help determine how often the collaboration graph needs to be updated to retain the benefits observed here.

In addition, our experiments show that the distances reflect client heterogeneity and that the resulting aggregation improves accuracy, but they do not test directly whether the distances rank the peers whose blocks would most benefit a given client. A block-transfer analysis would establish this link. Two further controls would sharpen the attribution of the gains. Because the probe is built from class-conditional statistics, the server has access to each client's label frequencies, which could themselves define an affinity between clients; activation-pattern distances differ in that they are computed per layer and change as the models train, but we do not compare against such a label-based affinity here. Similarly, a uniform mixing baseline that also keeps the classifier and batch-normalization statistics local would isolate the contribution of peer selection from that of local personalization. Finally, because LAGA recomputes its weights from the current models, it belongs to the class of similarity-driven rules that \citet{yin2026pfedccg} show can drift toward weakly connected groups of clients; whether and when this occurs in LAGA is not examined here.

Future work will examine the convergence of LAGA when local training and changes in the collaboration graph interact across rounds. We also aim to identify which properties of the architecture and the client data distributions make activation-pattern geometry a useful signal for collaboration. A further direction is to use this divergence to trigger aggregation, so that clients exchange model updates when changes in their representation geometry warrant collaboration. We will study whether this event-triggered scheme can reduce communication while preserving the accuracy of the personalized models.

\section*{Acknowledgements}
This research was funded by the projects PID2023-146569NB-C21 and PID2023-146569NB-C22 supported by MICIU/AEI/10.13039/501100011033 and ERDF/UE. Cristian Pérez-Corral received support from the \textit{Conselleria de Educación, Cultura, Universidades y Empleo} (reference CIACIF/2024/412) through the European Social Fund Plus 2021–2027 (FSE+) program of the \textit{Comunitat Valenciana}. Alberto Fernández-Hernández was supported by the predoctoral grant PREP2023-001826 funded by MICIU/AEI/10.13039/501100011033 and ESF+. Manuel F. Dolz was supported by grant {\small CNS2025-165098} funded by {\small MICIU/AEI/10.13039/501100011033} and by the Plan Gen--T grant {\small CIESGT/2026/011} of the \emph{Generalitat Valenciana}.
\printcredits
\section*{Data and code availability}
All datasets used in this work are publicly available. The source code of LAGA and of the baseline implementations, the experiment configurations, and the per-run results are available at Zenodo~\citep{percor2026lagacode}.
\bibliographystyle{cas-model2-names}
\bibliography{cas-refs}\clearpage

\end{document}